\documentclass[lettersize,journal]{IEEEtran}
\usepackage{amsmath,amsfonts}
\usepackage{algorithm}
\usepackage{array}
\usepackage[caption=false,font=normalsize,labelfont=sf,textfont=sf]{subfig}
\usepackage{textcomp}
\usepackage{stfloats}
\usepackage{url}
\usepackage{verbatim}
\usepackage{graphicx}
\usepackage{cite}
\usepackage{booktabs} 
\usepackage{algorithm}
\usepackage{algpseudocode}
\usepackage{amsmath}
\usepackage{multirow} 

\usepackage{needspace}
\usepackage{tcolorbox}
\tcbuselibrary{skins}
\newtcolorbox{promptbox}{
    colframe=blue!70!black,
    colback=white,
    title=Prompt Example,
    fonttitle=\bfseries,
    boxed title style={colback=blue!70!black},
    attach boxed title to top center={yshift=-2mm},
    arc=4pt,
    boxrule=1pt,
    left=10pt,right=10pt,top=8pt,bottom=8pt
}

\usepackage{bbm}
\newtheorem{proposition}{Proposition}

\begin{document}

% \title{ToolRoute: Training-Free Tool Context Routing for Efficient and Capable Autonomous Agent Runtimes}

% \title{ToolRoute: QoS-Aware Context Governance for Agent-as-a-Service Runtimes}

\title{ToolRoute: QoS-Aware Context Routing for Agent-as-a-Service Runtimes}

\author{Jize Wang, Zifei Shan, Hongbo Jin, Xinyi Le,~\IEEEmembership{Member,~IEEE,}\\ Cailian Chen,~\IEEEmembership{Senior Member,~IEEE,} Xinping Guan,~\IEEEmembership{Fellow,~IEEE}

\thanks{(Corresponding author: Cailian Chen.)}%
\thanks{Jize Wang, Xinyi Le, Cailian Chen, and Xinping Guan are with the School of Automation and Intelligent Sensing, Shanghai Jiao Tong University, Shanghai 200240, China (e-mail: jizewang2000@sjtu.edu.cn, lexinyi@sjtu.edu.cn, cailianchen@sjtu.edu.cn, xpguan@sjtu.edu.cn). }
\thanks{Cailian Chen and Xinyi Le are also with the National Key Laboratory of Avionics Integration and Aviation System-of-Systems Synthesis, Shanghai 200241, China. }
\thanks{Zifei Shan is with Tencent, Shanghai 200232, China (e-mail: zifeishan@tencent.com).}
\thanks{Hongbo Jin is with the Hong Kong University of Science and Technology, Hong Kong SAR, China (e-mail: Joejinhb@outlook.com).}
}
\maketitle

% \begin{abstract}
% LLM-based autonomous agent runtimes like OpenClaw have emerged as a new paradigm for general-purpose task solving, operating in open-ended loops with high autonomy through proactive real-world action. 
% However, such autonomy often comes at the cost of inefficient tool usage, leading to excessive context growth, unnecessary interactions, and poor token efficiency. 
% We identify three failure modes across the tool-calling lifecycle: irrelevant tool schemas inflate context before execution; important observations become difficult to recover as tool histories accumulate; and without termination control, agents sink into unproductive redundant exploration and ultimately fail to deliver valid solutions. 
% We present ToolRoute, a training-free runtime framework that integrates task-relevant tool selection, observation recaps, and interaction budget control. These components respectively manage capability exposure, evidence accessibility, and trajectory growth.
% Across multiple agent runtimes evaluated on GAIA, Terminal-Bench V2.0, and SWE-Verified Easy100, 
% ToolRoute reduces execution cost in most settings, with
% accuracy and cost effects varying across configurations.
% Ablations characterize the distinct component roles and
% their combined accuracy--efficiency trade-offs.
% Cross-model and skill routing experiments further verify its robust generalizability.

% \end{abstract}

% \begin{IEEEkeywords}
% LLM-based agents, tool routing, context management, efficient inference.
% \end{IEEEkeywords}

\begin{abstract}
Agent-as-a-Service (AaaS) runtimes like OpenClaw have emerged as a new paradigm for general-purpose task solving: an LLM orchestrator selects and invokes external services in open-ended loops with high autonomy, and acts on the user's behalf. However, such autonomy often degrades the quality of service (QoS): inefficient service usage leads to excessive context growth, unnecessary interactions, and poor token efficiency. We identify three failure modes across the service invocation lifecycle: irrelevant service descriptions inflate context before execution; important observations become difficult to recover as invocation histories accumulate; and without termination control, agents sink into unproductive redundant exploration and ultimately fail to deliver valid solutions. We present ToolRoute, a training-free runtime middleware that integrates task-relevant service selection, observation recaps, and interaction budget control. These components respectively manage capability exposure, evidence accessibility, and trajectory growth. Across three agent runtimes evaluated on GAIA, Terminal-Bench V2.0, and SWE-Verified Easy100, ToolRoute improves QoS in most settings. On GAIA, it improves OpenClaw's accuracy from 50.9\% to 54.5\% while reducing token consumption by 26.0\% and cost by 20.4\%. Ablations characterize the distinct component roles and their combined accuracy–efficiency trade-offs, and cross-model and skill routing experiments further verify its generalizability.
\end{abstract}

\section{Introduction}

\begin{figure*}[t]
    \centering
    \includegraphics[width=0.99\textwidth]{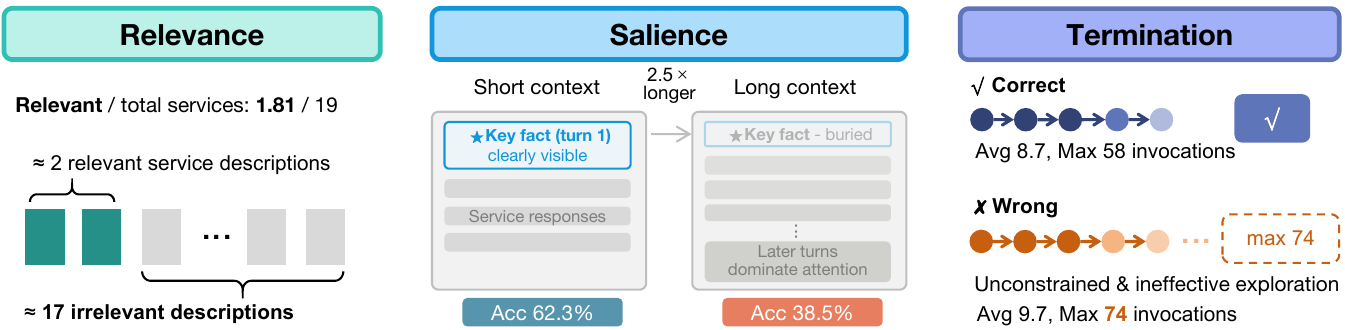}
    \caption{Three failure modes across the service invocation lifecycle. Left: most tasks require only a few relevant services, yet every description is injected into every prompt. Middle: accuracy degrades sharply as invocation histories grow, reflecting salience loss of early key observations. Right: incorrect trajectories spiral into prolonged exploration with no termination signal. 
    }

    \label{fig:motivation}
\end{figure*}

\IEEEPARstart{R}{ecent} advances like OpenClaw~\cite{openclaw} have given rise to LLM-based autonomous agent runtimes, which are increasingly offered as Agent-as-a-Service (AaaS)~\cite{kagraph}: a user states a goal, and the runtime delivers the result by selecting and invoking external services on the user's behalf. 
These runtimes operate proactively in open-ended environments through dynamic, iterative interaction with the services exposed by underlying systems, and have unlocked strong performance on tasks that demand long chains of heterogeneous service invocations~\cite{toolllm, agencybench}.

The autonomous nature of this loop, however, introduces a structural tension. AaaS runtimes accumulate context across turns. Service descriptions, intermediate observations, failed attempts, recovery behaviors, and every token in that history are re-billed at each step. As interaction horizons grow, this creates compounding inefficiency: costs snowball~\cite{cost, chain}, and latency increases. The accumulated context begins to impair the reasoning it is intended to support~\cite{arc, helmet}.

We trace this impairment to three specific dimensions in the service invocation lifecycle, as illustrated in Figure~\ref{fig:motivation}.
\textit{\textbf{(i) Relevance.}} Before each invocation, the description of every available service is injected into the prompt, regardless of the request. 
The runtimes we examine expose 11 to 19 services, yet a typical task invokes fewer than two. The remaining descriptions are pure overhead: they consume tokens without contributing to the answer and crowd out task-relevant signals in the LLM's context.
\textit{\textbf{(ii) Salience.}} After each invocation, the service response is appended to a growing history. As this history accumulates, LLM attention shifts toward recent turns, and a response obtained early in a trajectory may be effectively invisible by the time the agent needs it~\cite{effectivecontext}. In our measurements on a 165-task validation set, accuracy falls from 62.3\% under short histories to 38.5\% under long ones.
\textit{\textbf{(iii) Termination.}} 
Without a termination condition, the trajectory continues for as long as the agent keeps proposing calls, and incorrect trajectories explore longer than correct ones: 9.7 calls on average and up to 74, against 8.7 and 58 for correct ones~\cite{recovery}. The extra calls rarely recover the task. They mostly add context overhead and delay failure.

These three failure modes are distinct in timing, mechanism, and remedy, yet they share a common root: agents treat the context associated with service use as something to accumulate rather than to manage.
Existing work
addresses related but different problems. Provider selection
methods~\cite{routellm, clawrouter, masrouter, routemoa} decide which model serves a request but leave the accumulating context untouched.
Context management methods, including compression, retrieval, and memory~\cite{promptcompression, lightrag, ragcache, amem, hiagent},
reduce what the model must read but generally operate outside the native invocation loop of the runtime.
Neither line addresses what is specific to AaaS: how service descriptions, returned observations, and the invocation trajectory itself accumulate within a single budget while the task is still being composed.

To address these failure modes, we present ToolRoute, a runtime middleware that intervenes at each stage of the service invocation lifecycle. (1) \textit{Schema Routing} filters the service registry to a request-relevant subset before reasoning begins, reducing irrelevant descriptions from the outset. (2) \textit{Salience 
Anchor} extracts and amplifies key facts from service observations after each invocation, making critical results more accessible as the trajectory grows. (3) \textit{Soft Turn Limit} 
provides a controlled transition from exploration to synthesis, reducing unproductive invocation and premature abandonment. Building on established ideas in service selection, response summarization, and budget control, our contribution is their integration within AaaS runtimes and a systematic study of their individual and combined effects.
Because ToolRoute sits between the agent core and the service registry, it is runtime-agnostic and non-invasive: it requires no change to the underlying LLM, no retraining, and no modification of service implementations, which is essential for deployment across heterogeneous AaaS platforms.

We characterize the QoS of an AaaS runtime by three attributes: accuracy, i.e., whether a trajectory terminates with a correct answer; cost, measured both by token consumption and by monetary expense; and latency, measured as the end-to-end duration of a task.
Across the evaluated runtimes and benchmarks, ToolRoute improves QoS in most settings.
On GAIA, ToolRoute improves OpenClaw accuracy from 50.9\% to 54.5\% and reduces token consumption by 26\% and total cost by 20.4\%. 
Ablations show that the components affect different aspects of execution: Schema Routing provides the main observed accuracy gain, while the full configuration achieves comparable accuracy at lower cost than routing alone. Cross-model evaluations and the extension from service routing to skill routing validate the robustness and generalizability of contextual routing.

In summary, our contributions are as follows:
\begin{itemize}

    \item We identify three distinct failure modes across the service invocation lifecycle, corresponding to relevance, salience, and termination, that jointly limit the QoS of AaaS runtimes.

    \item We develop \textbf{ToolRoute}, a training-free, runtime-agnostic service middleware that integrates relevance-aware service selection, task-relevant observation recaps, and soft interaction budget control across the invocation lifecycle.

    \item We conduct a systematic empirical study across three benchmarks and multiple agent runtimes, examining the accuracy-efficiency trade-off through component ablations, budget sensitivity analysis, cross-model evaluations, and extension from service routing to skill routing.

\end{itemize}

\section{Related Work}

\textbf{Agent-as-a-Service Runtimes.}
Agent-as-a-Service (AaaS) has recently been framed as a service paradigm. LLM-based agents register on shared platforms as composable service units~\cite{kagraph}. Service value derives from delegating goals~\cite{asc}. A recent roadmap organizes this paradigm around modeling, organization, operation, and governance, and argues that description, composition, delivery, and governance remain the core concerns of service computing while the service object shifts from a function to an autonomous entity~\cite{asc}. At the execution level, modern agent runtimes like OpenClaw act as stateful substrates that host such agents: they assemble context windows, dispatch tool calls, persist trajectory state across turns, and govern resource budgets for long-running workflows~\cite{agentlibos, caveagent, agentix, openclaw}. These platforms solve open-ended tasks by chaining sequential invocations to gather evidence and validate intermediate outputs~\cite{gaia, kinniment2023evaluating}. Because service descriptions are re-sent at every step and every response, the operating cost of a runtime is determined mainly by what it carries~\cite{trajectory_reduction, complexity_trap}. Our work targets this consumer-side cost.

% \textbf{Agent Runtime Infrastructure.}
% Modern agent runtimes serve as stateful execution substrates that host LLM-based autonomous agents, separating the model’s reasoning logic from low-level execution orchestration~\cite{agentlibos, caveagent, agentix}. An agent only defines task goals, role prompts and available capabilities, while runtimes such as OpenClaw~\cite{openclaw} undertake the full multi-turn interaction loop: they assemble context windows, dispatch tool calls, persist trajectory state across turns, and govern resource budgets for long-running workflows. These platforms enable agents to solve open-ended complex tasks by chaining sequential tool/skill invocations to gather evidence and validate intermediate outputs~\cite{gaia, kinniment2023evaluating}. However, rich tool schema, observation and historical action traces are appended to each round of prompt, which triggers compounding token overhead as trajectories extend~\cite{trajectory_reduction, complexity_trap}. Lengthy histories bury early critical evidence and induce context rot~\cite{contextrot}, and agents sink into fruitless repeated exploration that ultimately fails target tasks~\cite{complexity_trap, beyond_max_tokens}. Our work addresses these context inefficiencies native to agent runtime execution.

\textbf{Quality of Service for Agent Services.}
QoS-aware service selection is a classical problem: given a community of services that offer the same functionality with different non-functional trade-offs, a requester selects the member that best satisfies its QoS requirements~\cite{zeng2004, retrospective}. Representative QoS models characterize a service by execution price, execution duration, reputation, and successful execution rate~\cite{zeng2004}, and later models add availability, throughput, popularity, and response size~\cite{zheng2009}. When LLM-based services enter this picture, the same attributes reappear with new content: recent work lists pricing, reliability, response time, accuracy, and hallucination rate among the QoS constraints of agent orchestration~\cite{retrospective}. Two assumptions underlie this line of work: QoS values are declared by providers or estimated from historical observations, and they are comparable across candidates before selection. Neither assumption holds in an AaaS runtime. The service description exposes only functional text and parameter schemas, so non-functional attributes cannot be compared before the first invocation; and cost and latency are realized along the trajectory. We therefore adopt a service-level QoS vector of accuracy, cost, and latency, measured per task.

\begin{figure*}[t]
    \centering
    \includegraphics[width=0.99\textwidth]{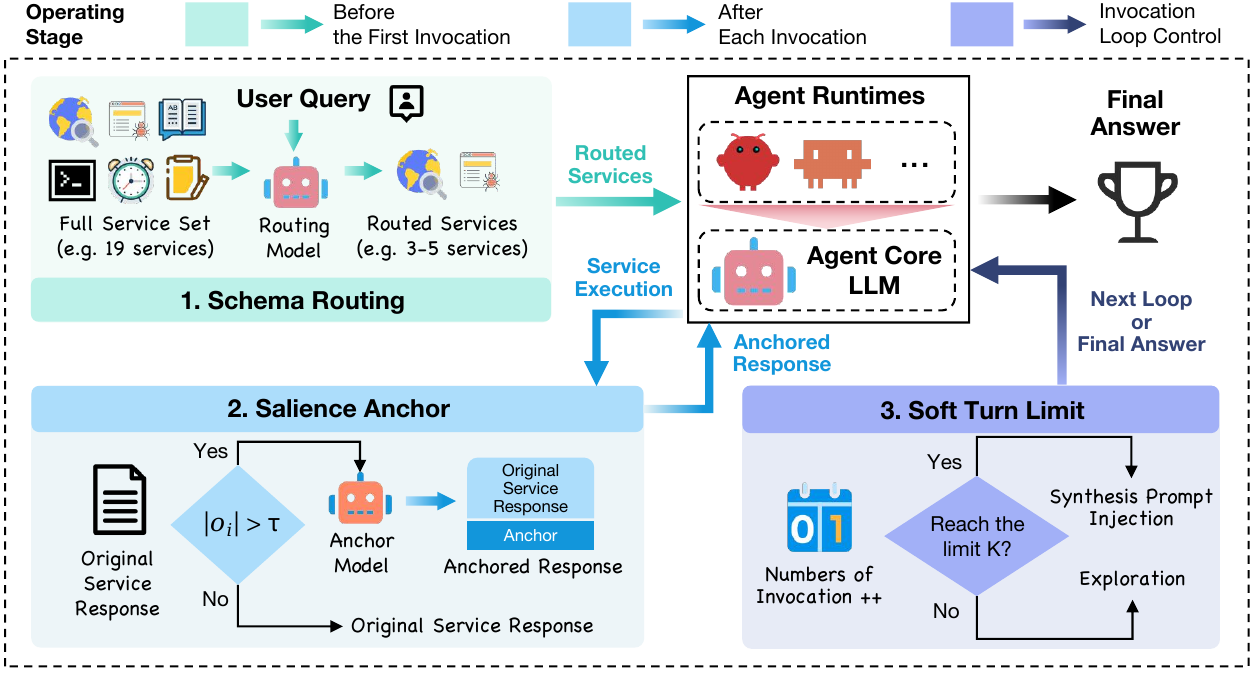}
    \caption{ToolRoute augments AaaS runtimes at distinct points of the service invocation lifecycle. Schema Routing (before the first invocation) filters the full service set to a query-relevant subset. Salience Anchor (after each invocation) appends a task-focused recap to amplify critical findings. Soft Turn Limit (loop control) prompts the agent to synthesize a final answer from accumulated evidence once the budget is reached.}
    \label{fig:framework}
\end{figure*}

\textbf{Provider Selection and Model Routing.}
Selecting a provider among functionally equivalent candidates is the classical service-selection problem~\cite{retrospective}. In the LLM literature the same decision appears as model routing, where requests are dispatched to models of different cost and capability~\cite{routellm, routerdc, zooter}. ClawRouter extends this logic to OpenClaw-style runtimes~\cite{clawrouter}, and routing has also been studied for multi-agent ensembles~\cite{masrouter, routemoa}. These methods decide who serves a request and treat the request itself as fixed, which is reasonable when a request is a single call. In an AaaS runtime, a request expands into a trajectory of dozens of invocations. The cost is determined by two factors: the unit price of the model and
the amount of context the trajectory carries. Provider selection and context management are therefore complementary: the former chooses the provider, the latter governs what the consumer retains~\cite{plantwin}.

% A mature line of cost-reduction research focuses on dynamically assigning queries to LLMs with varied costs. Representative works including RouteLLM~\cite{routellm}, RouterDC~\cite{routerdc}, and ZOOTER~\cite{zooter} target standalone LLM agent requests, optimizing model selection for isolated single-turn or short-session tasks without accounting for long cyclic tool trajectories inside execution substrates. ClawRouter~\cite{clawrouter} extends model routing logic to full OpenClaw-style agent runtimes, proving adaptive model dispatch can cut inference expense while retaining task performance. However, runtime-level optimization remains underexplored in this research branch. Existing model routing methods focus on model selection for cost control, while ignoring context accumulation within agent runtime loops. 
% ToolRoute complements model routing by routing information within the tool interaction pipeline.

\textbf{Service Selection.}
Service selection reduces the capability space exposed to a requester by identifying the services relevant to a task. Retrieval-based approaches rank service descriptions by lexical matching, such as BM25~\cite{bm25}, or by embedding similarity~\cite{bge_m3}; LLM-based approaches condition the decision on the task instead. In service computing, closely related problems include Web API and mashup recommendation~\cite{lmsr, mars}, bundle recommendation that covers a requirement with a set of services~\cite{csbr}, and QoS-aware skill recommendation under explicit budget and risk constraints~\cite{skillselect}. These methods produce a candidate set before use and are evaluated by ranking quality. Our setting differs in two respects: selection happens once, before the first invocation, and its effect is measured downstream. What matters is not only whether the relevant services were selected, but how much the resulting trajectory costs and whether it still terminates correctly.

% Tool selection reduces the capability space exposed to an
% agent by identifying tools relevant to the current task.
% Retrieval-based approaches rank tool schemas using lexical
% matching, such as BM25~\cite{bm25}, or semantic similarity
% from embedding models, such as BGE-M3~\cite{bge_m3}.
% LLM-based selection instead
% uses task-conditioned reasoning to identify relevant
% capabilities. ToolRoute adopts LLM-based selection and combines it
% with evidence recaps and budget control, extending
% the empirical study beyond initial tool selection.

\textbf{Service Response and Context Management.}
A separate body of work manages what the model reads. Prompt compression reduces input length through pruning or distillation~\cite{promptcompression, lingua}; retrieval-augmented generation improves the relevance and reuse of retrieved content~\cite{lightrag, ragcache}; long-term memory systems retain information across sessions~\cite{amem, hiagent}; and recent evidence suggests that simple observation masking can match LLM-based summarization for agent context management~\cite{complexity_trap}. Middleware-level controls have also been proposed to bound what a planner observes through disclosure budgets~\cite{plantwin}. These methods treat the model input as a single stream. In an AaaS runtime the stream has three distinguishable parts: service descriptions, service responses, and the invocation record. They behave differently: descriptions are static and can be filtered once, responses are large but individually summarizable, and the record grows monotonically and cannot be shortened without losing evidence. ToolRoute manages the three parts, allowing a training-free middleware to remain effective across runtimes.

% A rich body of work optimizes context efficiency for LLMs and agent programs. 
% Prompt compression methods~\cite{promptcompression, lingua} reduce input length through token pruning or distillation, while retrieval-augmented generation approaches such as LightRAG~\cite{lightrag} and RAGCache~\cite{ragcache} improve relevance and reuse of retrieved context. DTDR~\cite{dtdr} reduces prompt overhead via embedding-based tool retrieval. Long-term memory management systems including A-MEM~\cite{amem} and HiAgent~\cite{hiagent} enable selective retention of information across sessions via hierarchical memory structures. 
% While these methods demonstrate improvements in their respective settings, most designs operate separately from the native execution loop of modern agent runtimes. ToolRoute takes a distinct starting point: examining context efficiency through the lens of the tool-calling lifecycle, and providing a training-free plug-and-play framework across diverse agent runtimes.

\section{Method}
In this section, we introduce ToolRoute, a training-free middleware that governs the context of an Agent-as-a-Service (AaaS) runtime. ToolRoute intervenes at three stages of the service invocation lifecycle: before the first invocation, while service responses accumulate, and at trajectory termination. The components have distinct operational roles. Schema Routing reduces irrelevant service exposure; Salience Anchor keeps task-relevant evidence accessible within the retained invocation history; and Soft Turn Limit bounds further interaction. Their effects on QoS depend on the trajectory they jointly produce, and none of the three is uniformly beneficial in isolation. We first formulate the problem and define the QoS vector of a session in Sections~\ref{sec:problem_formulation} and~\ref{sec:qos_model}, then describe Schema Routing, Salience Anchor, and Soft Turn Limit in Sections~\ref{sec:schema_routing}--\ref{sec:turn_limit}. The complete inference procedure is summarized in Section~\ref{sec:inference_pipeline}.

\subsection{Problem Formulation}
\label{sec:problem_formulation}

An AaaS runtime delivers a task by composing external services at execution time. We model one delivery as a \emph{service session}: given a request $q$ and the set of services $\mathcal{T}=\{s_1,\dots,s_n\}$ exposed by the runtime, an agent core LLM issues a sequence of invocations $a_1,\dots,a_T$, each returning a response $o_t$. Unlike a classical composite service, whose structure is fixed before execution, the composition here is decided step by step, and the runtime carries the entire session state inside the context it sends to the model. Service descriptions and the record of past invocations together with their responses are re-transmitted at every step. If the runtime exposes the full service set, the context at step $t$ is:
\[
\mathcal{C}^{\mathrm{base}}_t=\{q,\; D(\mathcal{T}),\; \mathcal{O}_t\},
\qquad D(\mathcal{T})=\{d_s : s\in\mathcal{T}\},
\]
where $d_s$ is the service description of $s$ and $\mathcal{O}_t=\{o_1,\dots,o_t\}$. Because the context is never released between steps, the session pays repeatedly for information it has already received.

ToolRoute constructs a governed context instead:
\[
\mathcal{C}_t=\{q,\; D(\mathcal{T}_r),\; \hat{\mathcal{O}}_t\},
\]
where $\mathcal{T}_r\subseteq\mathcal{T}$ are the services exposed for this request and $\hat{\mathcal{O}}_t$ is the retained representation of the responses obtained up to step $t$.
The governance policy is the triple $\pi=(\rho,\alpha,K)$: an \emph{exposure policy} $\rho$ that selects which service descriptions are visible, a \emph{representation policy} $\alpha$ that decides how each response is carried forward, and a \emph{termination policy} $K$ that bounds the number of invocations. Sections~\ref{sec:schema_routing}--\ref{sec:turn_limit} instantiate the three in turn.

\subsection{QoS Model for Agent Services}
\label{sec:qos_model}

Following classical QoS models for composite services~\cite{zeng2004}, we characterize a session by a vector. For a policy $\pi$ and a request $q$, a session issues $T$ invocations, produces a final answer $y$ with per-step output $y_t$, and occupies an end-to-end duration. We define
\[
\mathbf{q}(\pi)=\big\langle \mathrm{Acc}(\pi),\, J(\pi),\, L(\pi) \big\rangle,
\]
where
\begin{itemize}
\item $\mathrm{Acc}(\pi)=\mathbbm{1}[y \text{ correct}]$ is the accuracy of the
session, defined at the level of the whole trajectory;
\item $J(\pi)=\sum_{t=1}^{T}\big(c_{\mathrm{in}}|\mathcal{C}_t|
      + c_{\mathrm{out}}|y_t|\big) + J_{\mathrm{aux}}$
is the accumulated monetary cost, with $c_{\mathrm{in}}$ and
$c_{\mathrm{out}}$ the per-token prices of the agent core model and
$J_{\mathrm{aux}}$ the cost of the auxiliary models used by $\rho$ and
$\alpha$;
\item $L(\pi)$ is the end-to-end duration of the session.
\end{itemize}

Two properties distinguish $\mathbf{q}$ from a classical QoS vector.
First, $J$ is not a price declared by a provider but a quantity accumulated
by the consumer: the runtime is billed for every token it re-sends, so the
cost of a service depends on the state of the session in which it is
invoked. Second, $\mathrm{Acc}$ is a property of the trajectory and cannot be
attributed to a single invocation.

\begin{proposition}[Quadratic accumulation]
\label{prop:quadratic}
If the retained context grows by at least $\delta>0$ tokens per invocation, then $J(T)\ge c_{\mathrm{in}}\,\delta\,T(T+1)/2$. The cost of a session is therefore $\Omega(T^{2})$ in its length.
\end{proposition}

Proposition~\ref{prop:quadratic} explains why the three policies act on
different factors of the same objective. Reducing the exposed set from
$\mathcal{T}$ to $\mathcal{T}_r$ lowers the per-step term
$|\mathcal{C}_t|$; reducing the growth rate $\delta$ lowers the increment
per step; and bounding $T$ by $K$ shortens the summation. The design
problem is to choose $\pi$ so that the session approaches the
accuracy--cost frontier, i.e., to maximize $\mathrm{Acc}$ under a cost
budget $B$, or equivalently to minimize $J$ subject to
$\mathrm{Acc}\ge a_0$, where $a_0$ is a service level objective on answer correctness.
We do not solve this problem in closed form. In Section~\ref{sec:analysis}, we report where each policy combination places a session relative to the frontier.

\subsection{Schema Routing}
\label{sec:schema_routing}

Schema Routing instantiates the exposure policy $\rho$:
\[
\mathcal{T}_r=\rho(q,\mathcal{T})=f_{\mathrm{route}}\big(q,\{d_s:s\in\mathcal{T}\}\big),
\quad \mathcal{T}_r\subseteq\mathcal{T}.
\]
In classical QoS-aware selection, candidates are ranked by declared or
predicted non-functional attributes. Such attributes are absent here: a
service description exposes functional text and a parameter schema only.
Selection is therefore conditioned on functional relevance to the request,
and its QoS effect is realized later, through the size of the description
set that is re-sent at every step, i.e., through the per-step term
$|\mathcal{C}_t|$ of the cost. Since exposure is fixed before the first
invocation, that contribution is constant for the whole session.

The routing model operates over normalized service descriptions. After routing,
the selected services are mapped back to the corresponding runtime
identifiers before execution.
Only routed descriptions are exposed to the agent core LLM, while excluded
services remain invisible throughout the task execution. Routing is
performed once before the first invocation, which confines routing overhead
to a single call.

\begin{algorithm}[t]
\caption{ToolRoute Inference Procedure}
\label{alg:toolroute}
\small
\begin{algorithmic}[1]
\Require User query $q$, service set $\mathcal{T}$ with descriptions
$\{d_s\}$, invocation budget $K$, length threshold $\tau$

\State $\mathcal{T}_r \gets \rho(q,\mathcal{T})=f_{\mathrm{route}}(q,\{d_s:s\in\mathcal{T}\})$
\State Initialize context $\mathcal{C} \gets [q;\,D(\mathcal{T}_r)]$
\State Initialize an empty recap queue $\mathcal{Q}$
\State $n \gets 0$

\While{true}
    \State Generate next action $a$ using agent core LLM
    \If{$a$ is a final answer}
        \State \Return $a$
    \EndIf

    % \If{$n \geq K$}
    %     \State Inject synthesis instruction into $\mathcal{C}$
    %     \State Block further invocations during synthesis
    %     \State Generate final answer $y$ from $\mathcal{C}$
    %     \State \Return $y$
    % \EndIf

    \If{$n \geq K$}
    \State Block invocation $a$
    \State Append budget-exhaustion feedback containing
           the synthesis instruction to $C$
    \State \textbf{continue}
\EndIf

    \State Invoke service $a$ and obtain response $o$

    \If{$|o| > \tau$}
        \State Asynchronously compute $r \gets \alpha(q,o)=f_{\mathrm{anchor}}(q,o)$
        \Statex \hspace{\algorithmicindent}
        and enqueue $r$ in $\mathcal{Q}$ when ready
    \EndIf

    \State Append $o$ and available recaps $R$ from $\mathcal{Q}$
    \Statex \hspace{\algorithmicindent}
    to $\mathcal{C}$ without waiting for pending recaps
    \State Remove appended recaps from $\mathcal{Q}$
    \State $n \gets n+1$
\EndWhile
\end{algorithmic}
\end{algorithm}

\subsection{Salience Anchor}

Salience Anchor instantiates the representation policy $\alpha$, which
decides how each service response is carried forward in the context. For a
response $o_i$ longer than $\tau$ characters, an auxiliary
model generates a task-conditioned recap:
\[
r_i=\alpha(q,o_i)=f_{\mathrm{anchor}}(q,o_i),
\qquad |o_i|>\tau .
\]
Responses below $\tau$ are carried forward unchanged, so anchoring adds
nothing to them.

The policy is non-destructive and asynchronous. To avoid blocking agent
execution, the original response is immediately retained in the context,
while the recap is queued upon completion and appended at a later update:
\[
\hat{\mathcal{O}}_{t+1}=[\hat{\mathcal{O}}_t;\,o_t;\,R_t],
\]
where $R_t$ denotes the recaps completed and available at that update and
may be empty. A recap may therefore appear in a later interaction than the
response it summarizes, and the delay is not assumed to be zero.

The anchor model is instructed to retain decision-critical information,
including entities, numerical values, dates, URLs, and factual evidence,
while removing irrelevant formatting and redundancy. Salience Anchor adds task-relevant recaps to improve
evidence accessibility while preserving the original information, so any
statement in the final answer remains traceable to the response it came
from.

In cost terms, $\alpha$ works against the per-step term. A long response contributes both its original text and its recap, so
$|\hat{\mathcal{O}}_t|$ grows faster than it would without anchoring. The
policy pays off only if the added accessibility shortens the trajectory or
reduces the output generated per step, and its net effect on $J$ is
therefore not determined by the policy itself.

\subsection{Soft Turn Limit}
\label{sec:turn_limit}

% Soft Turn Limit places an upper
% bound on the number of service invocations a session may issue,
% \[
% N_{\mathrm{inv}}\leq K,
% \]
% and it changes what happens at that bound.

% Let $t_K$ denote the first step at which the bound is reached, i.e.,
% $N_{\mathrm{inv}}(t_K)=K$. At that step the runtime appends a synthesis
% instruction $s$ to the context and requests a single generation from the
% agent core LLM:
% \[
% \mathcal{C}^{\mathrm{syn}}_{t_K}=[\mathcal{C}_{t_K};\,s],
% \qquad
% y\sim p_\theta\big(\cdot\mid\mathcal{C}^{\mathrm{syn}}_{t_K}\big),
% \]
% where $p_\theta$ is the agent core model and $y$ is the returned answer.
% The instruction asks the model to answer from the evidence already in
% $\mathcal{C}_{t_K}$ and to perform no further exploration. The action space
% of this generation is restricted to answers: if the model emits a service
% invocation instead, the invocation is not executed and returns an execution
% error $\varepsilon$, which is appended to the context so that the next
% generation sees why the call failed.
% % 
% The qualifier \emph{soft} refers to this substitution. A
% hard budget would end the session with whatever state it had reached,
% typically a failure; a soft budget spends the last step asking for the best
% answer the collected evidence supports. 
Soft Turn Limit places an upper
bound on the number of service invocations a session may execute,
\[
N_{\mathrm{inv}}\leq K,
\]
and it changes what happens at that bound.

Let $t_K$ denote the first step at which the bound is reached, i.e.,
$N_{\mathrm{inv}}(t_K)=K$. After that step, the agent may return a
final answer normally. If it instead attempts another service invocation,
the runtime blocks the invocation and returns execution feedback
$\varepsilon$ containing a synthesis instruction $s$, which is appended
to the context:
\[
\mathcal{C}^{\mathrm{syn}}=[\mathcal{C};\,\varepsilon(s)],
\qquad
a\sim p_\theta\big(\cdot\mid\mathcal{C}^{\mathrm{syn}}\big),
\]
where $\mathcal{C}$ is the context at the blocked invocation,
$p_\theta$ is the agent core model, and $a$ is the next generated action.
The instruction asks the model to answer from the evidence already in
$\mathcal{C}$ and to perform no further exploration. If the model emits
another service invocation instead of an answer, that invocation is
also blocked and the feedback is returned again.
The qualifier \emph{soft} refers to this substitution. A
hard termination would end the session with whatever state it had
reached; the soft limit instead allows the agent to formulate an answer
from the collected evidence while blocking further service execution.

\subsection{Inference Pipeline}
\label{sec:inference_pipeline}

Algorithm~\ref{alg:toolroute} summarizes the complete procedure. ToolRoute manages context at the interface between the agent’s core LLM and service endpoints. It mediates all service calls and responses while preserving the reasoning model and the runtime’s scheduling policy. The three policies are
applied at three points of this loop without interfering with each other.

Given a query $q$ and the service set $\mathcal{T}$,
ToolRoute applies $\rho$ once, before the first invocation, and builds
the initial context from the request and the descriptions of the selected
services, $\mathcal{C}_0=[q;\,D(\mathcal{T}_r)]$. The agent core LLM then
reasons over this reduced description set for the rest of the session.

Each subsequent step is intercepted before its response reaches the context.
The response $o_t$ is returned to the agent as it is; if it exceeds $\tau$,
a recap is generated asynchronously and queued. The context update at that
step appends $o_t$ together with whatever recaps are already available, and
does not wait for those still pending. A recap may therefore enter the
context several steps after the response it summarizes, and the retained
context is the only state the session carries forward.

The loop terminates in two cases. If the agent core LLM judges that
sufficient evidence has been collected, it produces the final answer
directly. Otherwise, once the budget $K$ is reached, ToolRoute switches the
session from exploration to synthesis: it injects an explicit
answer-generation instruction and blocks further invocations.

% \begin{table*}[t]
%   \caption{Tool configurations of evaluated agent runtimes.
%   The number of tools denotes the total tools exposed to
%   the agent before schema routing.}
%   \label{tab:runtime_tools}
  
%   \centering
%   \small
%   \setlength{\tabcolsep}{2pt}
% \resizebox{\textwidth}{!}{
%   \begin{tabular}{l|ccc}
%     % 原表格内容
%     \toprule Tool Category & OpenCode & OpenClaw & Claude Code \\ \midrule \# Tools & 13 & 19 & 11 \\ \midrule Shell / Execution & \texttt{bash} & \texttt{exec}, \texttt{process} & \texttt{Bash} \\ File Read / Write & \texttt{read}, \texttt{write}, \texttt{edit}, \texttt{apply\_patch} & \texttt{read}, \texttt{write}, \texttt{edit} & \texttt{Read}, \texttt{Write}, \texttt{Edit}, \texttt{MultiEdit} \\ File Search & \texttt{glob}, \texttt{grep} & - & \texttt{Glob}, \texttt{Grep} \\ Web Search & \texttt{websearch} & \texttt{web\_search} & \texttt{WebSearch} \\ Web Fetch & \texttt{webfetch} & \texttt{web\_fetch} & \texttt{WebFetch} \\ Image / Vision & - & \texttt{image}, \texttt{image\_generate} & - \\ Task / Memory & \texttt{todowrite} & \texttt{memory\_search}, \texttt{memory\_get}, \texttt{cron} & - \\ Sub-agent & - & \texttt{sessions\_*\ }, \texttt{subagents} & \texttt{Task} \\ Code Intelligence & \texttt{lsp} & - & - \\ \bottomrule
%   \end{tabular}
% }

% \end{table*}

\begin{table*}[t]
  \caption{Major service configurations of the evaluated AaaS runtimes. 
  %The service count gives the number of services exposed to the agent before Schema Routing.
  Rows list the major categories, and individual services are named as each
  runtime exposes them.}
  \label{tab:runtime_tools}

  \centering
  \small
  \setlength{\tabcolsep}{4pt}
  \resizebox{\textwidth}{!}{
  \begin{tabular}{lccc}
    \toprule
    Service Category & OpenCode & OpenClaw & Claude Code \\
    % \midrule
    % \# Services & 13 & 19 & 11 \\
    \midrule
    Shell / Execution & \texttt{bash} & \texttt{exec}, \texttt{process} & \texttt{Bash} \\
    File Read / Write & \texttt{read}, \texttt{write}, \texttt{edit}, \texttt{apply\_patch} & \texttt{read}, \texttt{write}, \texttt{edit} & \texttt{Read}, \texttt{Write}, \texttt{Edit}, \texttt{MultiEdit} \\
    File Search & \texttt{glob}, \texttt{grep} & -- & \texttt{Glob}, \texttt{Grep} \\
    Web Search & \texttt{websearch} & \texttt{web\_search} & \texttt{WebSearch} \\
    Web Fetch & \texttt{webfetch} & \texttt{web\_fetch} & \texttt{WebFetch} \\
    Image / Vision & -- & \texttt{image}, \texttt{image\_generate} & -- \\
    Task / Memory & \texttt{todowrite} & \texttt{memory\_search}, \texttt{memory\_get}, \texttt{cron} & -- \\
    Sub-agent & -- & \texttt{sessions\_*}, \texttt{subagents} & \texttt{Task} \\
    Code Intelligence & \texttt{lsp} & -- & -- \\
    \bottomrule
  \end{tabular}
  }
\end{table*}

\section{Experiments}

\subsection{Experimental Setup}

\paragraph{AaaS Runtimes}
To evaluate ToolRoute across diverse autonomous agent paradigms, we conduct experiments on three representative AaaS runtimes: OpenClaw~\cite{openclaw}, OpenCode~\cite{opencode}, and Claude Code~\cite{claudecode}. These runtimes cover both general-purpose assistants and software engineering agents. OpenClaw represents an open-ended autonomous assistant that interacts with external tools for diverse real-world tasks, while OpenCode and Claude Code focus on coding workflows such as repository understanding, code modification, and execution-based verification.
Each runtime uses its default service configuration, and ToolRoute performs schema routing over the set of services each runtime exposes. Table~\ref{tab:runtime_tools} summarizes these configurations, including the number of available services and their major categories.
This evaluation allows us to examine the generalizability of ToolRoute across
different agent architectures and application domains.

\paragraph{Benchmarks and Metrics}
We evaluate ToolRoute on three complementary agent benchmarks: GAIA~\cite{gaia}, Terminal-Bench V2.0~\cite{terminalbench}, and SWE-Verified Easy100~\cite{swebench}, covering general assistance, terminal-based execution, and software engineering tasks. GAIA evaluates
general AI assistants on real-world tasks involving reasoning, multimodal
understanding, web browsing, and service usage, providing a testbed for
open-ended assistant scenarios. Terminal-Bench V2.0 focuses on realistic
terminal environments, requiring agents to execute multi-step workflows and
achieve verifiable outcomes under long-horizon service invocations.
SWE-Verified Easy100 is a subset of SWE-Verified containing 100 relatively
easier repository-level software engineering tasks with executable
verification, offering a controlled setting for coding agent evaluation.
We report the three QoS attributes defined in
Section~\ref{sec:qos_model}: accuracy, cost reported both as token
consumption and as monetary expense, and latency.

\paragraph{Models}
Unless otherwise specified, we use GLM-~5~\cite{glm} as the agent core LLM for all
experiments. For ToolRoute, the default routing model is GLM-5,
while the default anchor model is DeepSeek-V3.2~\cite{deepseek}. These two
auxiliary models account for the term $J_{\mathrm{aux}}$ in
Section~\ref{sec:qos_model}. To investigate whether ToolRoute is dependent on a
specific model configuration, we further conduct cross-model experiments on
GAIA by varying both the routing model and anchor model. Specifically, we
evaluate three combinations: (1) GLM-5 as the routing model with
DeepSeek-V3.2 as the anchor model, (2) HY3~\cite{hy3} as the routing model
with Qwen3.5-27B~\cite{qwen3.5} as the anchor model, and (3) GLM-5 as the
routing model with Qwen3.5-27B as the anchor model.

\paragraph{Baselines}
We use the default configuration of each runtime as the primary baseline. To
compare service selection strategies, we additionally evaluate
BM25~\cite{bm25} and embedding-based retrieval on OpenClaw. Both methods rank
serialized service descriptions (name, text, and parameters), against the initial task query and select the top two services.
BM25 uses lexical matching with $k_1=1.5$ and $b=0.75$. The embedding
baseline uses BGE-M3~\cite{bge_m3} with a maximum input length of 512 tokens
and ranks services by cosine similarity between normalized query and
description embeddings. Neither baseline uses Salience Anchor or Soft Turn
Limit, so both isolate the effect of LLM-based Schema Routing.

\paragraph{Implementation Details}
All experiments are conducted on the Harbor agent evaluation
platform~\cite{harbor}, which provides a unified environment for agent
execution and benchmark evaluation. We use the Serper API as the web search
backend. Salience Anchor is triggered when a service response exceeds 1600
characters, i.e., $\tau=1600$ in characters. Each runtime uses its default
service set and configuration. The values of invocation budget $K$ are listed in Appendix~A. We report mean per-task latency as the runtime-reported duration.

\paragraph{Prompts}
Schema Routing uses GLM-5 with temperature 0 and a maximum output length of
200 tokens. The routing model receives the task instruction and the available
service descriptions and returns a JSON list of selected services. Salience
Anchor uses DeepSeek-V3.2 with temperature 0 and a maximum output length of
2000 tokens to produce the recap of a long response. The synthesis
instruction injected at the budget (Section~\ref{sec:turn_limit}) is a fixed
prompt that asks the agent to answer from the evidence already collected.
All three prompts are given in Appendix~B.

\paragraph{Model Pricing and Cost Calculation}
Cost is computed from the input and output token consumption of each model at
the publicly available OpenRouter API rates (\url{https://openrouter.ai/}). The per-model prices are given in Appendix~C. These rates provide the accounting behind the monetary cost introduced in
Section~\ref{sec:qos_model}: for a model call,
\[
\mathrm{Cost} =
N_{\mathrm{in}} \times P_{\mathrm{in}}
+
N_{\mathrm{out}} \times P_{\mathrm{out}},
\]
where $N_{\mathrm{in}}$ and $N_{\mathrm{out}}$ denote the input and output
token counts and $P_{\mathrm{in}}$, $P_{\mathrm{out}}$ the corresponding
prices per token. The execution cost of a session aggregates all model calls,
\[
\mathrm{Total\ Cost} =
\mathrm{Cost}_{\mathrm{agent}}
+
\mathrm{Cost}_{\mathrm{routing}}
+
\mathrm{Cost}_{\mathrm{anchor}},
\]
where $\mathrm{Cost}_{\mathrm{agent}}$ is the sum over agent core calls and
the last two terms together form $J_{\mathrm{aux}}$.

\begin{table*}[t]

\caption{Results across different AaaS runtimes on GAIA, Terminal Bench V2.0, and SWE-Verified Easy100. Accuracy results with 95\% bootstrap confidence intervals are reported in Appendix~D.}
\label{tab:main_results}

\setlength\tabcolsep{2pt}
\centering
\resizebox{\textwidth}{!}{
\begin{tabular}{l|cccc|cccc|cccc}
\toprule
\multirow{2}{*}[-0.6ex]{Method}
& \multicolumn{4}{c|}{GAIA} 
& \multicolumn{4}{c|}{Terminal Bench V2.0}
& \multicolumn{4}{c}{SWE-Verified Easy100} \\
\cmidrule(lr){2-5}
\cmidrule(lr){6-9}
\cmidrule(lr){10-13}

& Acc (\%) & Token (K) & Latency (s) & Cost (\$)
& Acc (\%) & Token (K) & Latency (s) & Cost (\$)
& Acc (\%) & Token (K) & Latency (s) & Cost (\$) \\
\midrule

OpenClaw
& 50.9 & 282.4 & 156 & 26.9
& 19.1 & 243.3 & 308 & 13.2
& 46.0 & 340.6 & 300 & 20.9 \\

+ ToolRoute
& \textbf{54.5} & \textbf{209.1} & \textbf{109} & \textbf{21.4}
& \textbf{32.6} & 473.3 & 522 & 26.1
& \textbf{66.0} & 613.0 & 319 & 37.7 \\
\midrule

OpenCode
& 49.7 & 312.1 & 294 & 31.4
& 30.3 & 1068.8 & 890 & 49.4
& 79.0 & 374.8 & 262 & 22.9 \\

+ ToolRoute
& \textbf{57.6} & \textbf{280.6} & \textbf{154} & \textbf{29.1}
& \textbf{41.6} & \textbf{421.5} & \textbf{633} & \textbf{23.8}
& 78.0 & \textbf{172.1} & \textbf{216} & \textbf{10.7} \\
\midrule

Claude Code
& 48.5 & 1065.7 & 539 & 106.7
& 40.4 & 2692.8 & 1172 & 147.2
& 86.0 & 2469.2 & 825 & 150.2 \\

+ ToolRoute
& \textbf{50.9} & \textbf{248.6} & \textbf{277} & \textbf{26.0}
& \textbf{43.8} & \textbf{1205.7} & \textbf{996} & \textbf{67.5}
& 86.0 & \textbf{1533.5} & \textbf{546} & \textbf{94.1} \\

\bottomrule
\end{tabular}
}

\end{table*}

\begin{table*}[t]

\caption{Comparison of service selection methods on OpenClaw and GAIA.
All accuracy values are reported as percentages. Accuracy results with 95\% bootstrap confidence intervals are reported in Appendix~D.}
\label{tab:routing_comparison}

\centering
\small
\setlength{\tabcolsep}{7pt}
\resizebox{0.8\textwidth}{!}{
\begin{tabular}{l|cccc|ccc}
\toprule
Method
& Acc (\%) & L1 Acc & L2 Acc & L3 Acc
& Token (K) & Cost (\$) & Latency (s) \\
\midrule

OpenClaw
& 50.9 & 60.4 & 52.3 & 26.9
& 282.4 & 26.9 & 155.7 \\

+ BM25~\cite{bm25}
& 38.79 & 49.06 & 37.21 & 23.08
& 433.9 & 42.96 & 247.0 \\

+ Embedding~\cite{bge_m3}
& 41.21 & 45.28 & 40.70 & \textbf{34.62}
& 343.1 & 33.96 & 283.5 \\

+ Schema Routing (Ours)
& 53.9 & \textbf{67.9} & 52.3 & 30.8
& 254.5 & 25.5 & 145.9 \\

+ ToolRoute (Ours)
& \textbf{54.5} & 64.2 & \textbf{55.8} & 30.8
& \textbf{209.1} & \textbf{21.4} & \textbf{109.1} \\

\bottomrule
\end{tabular}
}

\end{table*}

\begin{table*}[t]

\caption{Results across different model combinations on OpenClaw and GAIA. ToolRoute remains effective across different routing and anchor model combinations. Metrics are computed on the same 165-task validation set, including 53 L1, 86 L2, and 26 L3 tasks. Bootstrap confidence intervals for Acc are reported in Appendix~D.}
\label{tab:cross_model}

\centering
\small
\setlength{\tabcolsep}{4pt}
% \resizebox{\textwidth}{!}{
\begin{tabular}{l|ll|cccc|cccc}
\toprule

Method & Routing & Anchor 
& Acc (\%) & L1 Acc & L2 Acc & L3 Acc 
& Token (K) & \# Tool Calls & Cost (\$) \\

\midrule

OpenClaw & --- & ---
& 50.9 & 60.4 & 52.3 & 26.9
& 282.4  & 9.1 & 26.9 \\

\midrule

\multirow{3}{*}{+ ToolRoute} 
& GLM-5 & DeepSeek-V3.2
& 54.5 & 64.2 & 55.8 & 30.8
& 209.1  & 9.2 & 21.4 \\

& HY3 & Qwen3.5-27B
& 55.2 & 60.4 & 57.0 & 38.5
& \textbf{187.0}  & \textbf{8.5} & \textbf{19.0} \\

& GLM-5 & Qwen3.5-27B
& \textbf{58.2} & \textbf{67.9} & \textbf{57.0} & \textbf{42.3}
& 210.9  & 8.7 & 21.8 \\

\bottomrule
\end{tabular}
% }

\end{table*}

\begin{table*}[t]

\caption{Ablation study of ToolRoute on OpenClaw and GAIA.
While individual modules may introduce accuracy-efficiency trade-offs,
their combination provides complementary benefits. The full system achieves similar accuracy to Routing alone with lower execution cost. Accuracy results with 95\% bootstrap confidence intervals are reported in Appendix~D.}
\label{tab:ablation}

\centering
\small
\setlength{\tabcolsep}{7pt}
\resizebox{\textwidth}{!}{
\begin{tabular}{l|l|ccc|cccccccc}
\toprule
& \multirow{2}{*}{Configuration} 
& Schema & Salience & Turn 
& Acc & L1 & L2 & L3 
& Token & Latency & \# Tool  & Cost \\
& 
& Routing & Anchor & Limit 
& (\%) & Acc & Acc & Acc
& (K) & (s) & Calls & (\$) \\
\midrule

Baseline
& OpenClaw
& & & 
& 50.9 & 60.4 & 52.3 & 26.9
& 282.4 & 155.7 & 9.1 & 26.9 \\

\midrule

\multirow{6}{*}{Ablation}

& Routing only
& \checkmark & & 
& 53.9 & 67.9 & 52.3 & 30.8
& 254.5 & 145.9 & 11.0 & 25.5 \\

& Anchor only
& & \checkmark &
& 36.4 & 52.8 & 34.9 & 7.7
& 223.5 & 136.8 & 9.2 & 22.2 \\

& Limit only
& & & \checkmark
& 32.1 & 32.1 & 31.4 & 34.6
& 239.3 & 93.6 & 10.2 & 23.9 \\

& Routing + Anchor
& \checkmark & \checkmark &
& 47.9 & 54.7 & 48.8 & 30.8
& 313.7 & 167.1 & 13.2 & 31.7 \\

& Routing + Limit
& \checkmark & & \checkmark
& 47.3 & 60.4 & 45.3 & 26.9
& 164.1 & 146.3 & 7.4 & 15.3 \\

& Anchor + Limit
& & \checkmark & \checkmark
& 51.5 & 60.4 & 54.7 & 23.1
& 193.6 & 113.4 & 7.2 & 19.7 \\

\midrule

Full
& ToolRoute
& \checkmark & \checkmark & \checkmark
& 54.5 & 64.2 & 55.8 & 30.8
& 209.1 & 109.1 & 9.2 & 21.4 \\

\bottomrule
\end{tabular}
}

\end{table*}

\begin{table}[t]

\caption{Overall schema routing quality evaluation on GAIA.}
\label{tab:schema_quality}

\centering
\small
\setlength{\tabcolsep}{10pt}

\begin{tabular}{l|ccc}
\toprule
 Metric & Precision & Recall & Micro F1 \\
\midrule
Score & 0.971 & 0.940 & 0.955 \\
\bottomrule
\end{tabular}

\end{table}

\begin{table}[t]

\caption{Per-call service F1 scores of schema routing on GAIA.}
\label{tab:schema_quality_per_tool}

\centering
\small
\setlength{\tabcolsep}{5pt}

\begin{tabular}{l|ccccc}
\toprule
Tool & Web Search & Web Fetch & Read & Image & Exec \\
\midrule
F1 & 0.987 & 0.987 & 0.943 & 0.857 & 0.819 \\
\bottomrule
\end{tabular}

\end{table}

\begin{table}[t]

\caption{Cost breakdown of ToolRoute on OpenClaw and GAIA.}
\label{tab:cost_breakdown}

\centering
\small
\setlength{\tabcolsep}{5pt}

\begin{tabular}{l|ccc|c}
\toprule
& Routing & Anchor & Answering & Total \\
\midrule
Cost (\$) & 0.12 & 0.41 & 20.91 & 21.44 \\
Percent & 0.56\% & 1.91\% & 97.53\% & 100\% \\
\bottomrule
\end{tabular}

\end{table}

\begin{table*}[t]

\caption{Token and interaction breakdown on OpenClaw and GAIA.}
\label{tab:token_breakdown}
\centering
\small
\setlength{\tabcolsep}{3pt}

\begin{tabular}{l|ccccc|ccc}
\toprule
\multirow{2}{*}[-0.6ex]{Method}
& \multicolumn{5}{c|}{Token Breakdown} 
& \multicolumn{3}{c}{Interaction Statistics} \\
\cmidrule(lr){2-6}
\cmidrule(lr){7-9}
& Sys Prompt
& Tool Schema
& Question
& Tool Results
& Assistant Output
& \# Tools
& \# Tool Calls
& \# LLM Calls \\
\midrule

OpenClaw
& 6073
& 4723
& 101
& 118406
& 4095
& 18.8
& 9.1
& 9.6 \\

+ ToolRoute
& \textbf{3895}
& \textbf{911}
& 97
& \textbf{104604}
& \textbf{2036}
& \textbf{4.1}
& \textbf{9.2}
& \textbf{9.0} \\

\bottomrule
\end{tabular}

\end{table*}

\begin{table*}[t]
\caption{Generalization of schema routing from a single service to skills on GAIA. Accuracy results with 95\% bootstrap confidence intervals are reported in Appendix~D.}
\label{tab:skill_routing}

\centering
\small
\setlength{\tabcolsep}{8pt}

\begin{tabular}{lcccc}
\toprule
Method 
& Acc (\%)
& Avg Input Token (K)
& Cost (\$)
& \# Avg Skills \\
\midrule

OpenCode
& 49.7
& 312
& 31.40
& -- \\

OpenCode + Skill
& 61.2
& 479
& 48.99  %48.05
& 10.0 \\

OpenCode + Skill + SkillRoute
& \textbf{64.2}
& \textbf{362}
& \textbf{37.15}  %\textbf{36.48}
& \textbf{2.1} \\

\bottomrule
\end{tabular}

\end{table*}

\subsection{Main Results}

\paragraph{Results Across AaaS Runtimes and Domains}
Table~\ref{tab:main_results} reports the three QoS attributes of ToolRoute
against the default configuration of each runtime on three benchmarks.
ToolRoute reduces execution cost in most settings while generally maintaining or improving accuracy.
On GAIA, ToolRoute improves accuracy by 3.6, 7.9, and 2.4 percentage points for OpenClaw, OpenCode, and Claude Code, respectively, while reducing cost by 20.4\%, 7.3\%, and 75.6\%. 

On Terminal-Bench, ToolRoute increases accuracy by 13.5, 11.3, and 3.4 percentage points for OpenClaw, OpenCode, and Claude Code, respectively. For complex coding tasks on SWE-Verified Easy100, ToolRoute improves OpenClaw accuracy by 20.0 percentage points, while significantly reducing OpenCode's and Claude Code's cost by 53.3\% and 37.4\%, respectively. This clearly demonstrates that ToolRoute effectively manages lengthy coding trajectories and execution feedback, enabling agents to focus on task-relevant information.
Interestingly, for OpenClaw on Terminal-Bench and SWE-Verified Easy100, ToolRoute increases cost while improving accuracy by enabling more effective exploration. The low baseline accuracy suggests incomplete task execution, leaving room for additional computation to improve task success. These results highlight that ToolRoute does not uniformly minimize expenditure. It balances accuracy and cost.

\paragraph{Comparison Across Service Selection Baselines}
Table~\ref{tab:routing_comparison} compares alternative service
selection methods on OpenClaw and GAIA. Schema Routing
achieves 53.9\% accuracy, outperforming BM25 (38.79\%) and
embedding-based retrieval (41.21\%), while also using fewer
input tokens and incurring lower cost and latency.
Both retrieval baselines underperform the default OpenClaw
configuration, indicating that restricting the service set
alone does not guarantee better task performance.
These results favor LLM-based task-conditioned selection
over lexical or embedding similarity in this setting.
The full ToolRoute configuration achieves comparable
accuracy to Schema Routing alone (54.5\% versus 53.9\%),
while further lowering the remaining QoS attributes: input tokens by 17.8\%, cost by 16.1\%, and latency by 25.2\%.

\paragraph{Results Across Models}
To investigate whether ToolRoute's effectiveness depends on specific routing or anchor models, we evaluate different model combinations on GAIA, as shown in Table~\ref{tab:cross_model}. All ToolRoute variants outperform the standard OpenClaw baseline. Using GLM-5 as the routing model and DeepSeek-V3.2 as the anchor model improves accuracy by 3.6 percentage points while reducing token consumption and cost by 26.0\% and 20.4\%, respectively. Replacing both auxiliary models with HY3 and Qwen3.5-27B improves accuracy by 4.3 percentage points over the baseline, while achieving reductions of 33.8\% in token consumption and 29.4\% in cost. The combination of GLM-5 and Qwen3.5-27B achieves the best overall performance, improving accuracy to 58.2\% with consistent gains across different difficulty levels.
The tested auxiliary-model combinations yield favorable results, suggesting that ToolRoute's observed benefits are not confined to a single model pairing.

\subsection{Further Analysis}

\label{sec:analysis}

\paragraph{Ablation Study}

We perform ablation experiments to understand the contribution of each ToolRoute component. As shown in Table~\ref{tab:ablation}, the full system improves accuracy from 50.9\% to 54.5\% while reducing token consumption by 26.0\%. The components act on different aspects of agent behavior. Schema Routing narrows the exposed service set and reduces description overhead, improving accuracy by 3.0 percentage points. However, it does not reduce invocations, suggesting that its primary contribution is more relevant tool selection. 

Salience Anchor appends task-relevant recaps without replacing original responses, so its effect on cumulative cost depends on the resulting trajectory. Asynchronous recap generation avoids blocking agent execution, allowing latency reductions despite additional model calls. Anchor alone reduces token usage but also lowers accuracy. The saving comes from shorter trajectories, not from better use of them. Soft Turn Limit bounds exploration costs but risks stopping before
sufficient evidence is collected. Limit only is the weakest configuration in the table. The budget therefore helps only once evidence has been
made usable by the other two components.

The combinations illustrate these trade-offs. Routing + Anchor achieves lower accuracy than Routing alone (47.9\% versus 53.9\%), alongside increased token usage and invocations. This pattern is consistent with additional recap context and prolonged exploration. Adding Turn Limit bounds further trajectory growth and recovers accuracy to 54.5\%. Routing + Limit achieves the lowest cost, while Anchor + Limit retains competitive accuracy with fewer invocations. Although the full system achieves similar accuracy to Routing alone (54.5\% versus 53.9\%), it further reduces input tokens by 17.8\% and cost by 16.1\%. 
Adding Anchor to Routing + Limit increases observed
accuracy from 47.3\% to 54.5\%, with higher cost.
Conversely, adding Soft Turn Limit to Routing + Anchor
reduces cost from \$31.7 to \$21.4. 
The additional components thus primarily improve the observed accuracy--efficiency trade-off. A case study is provided in Appendix~E.

\begin{figure}[t]
    \centering
    \includegraphics[width=\linewidth]{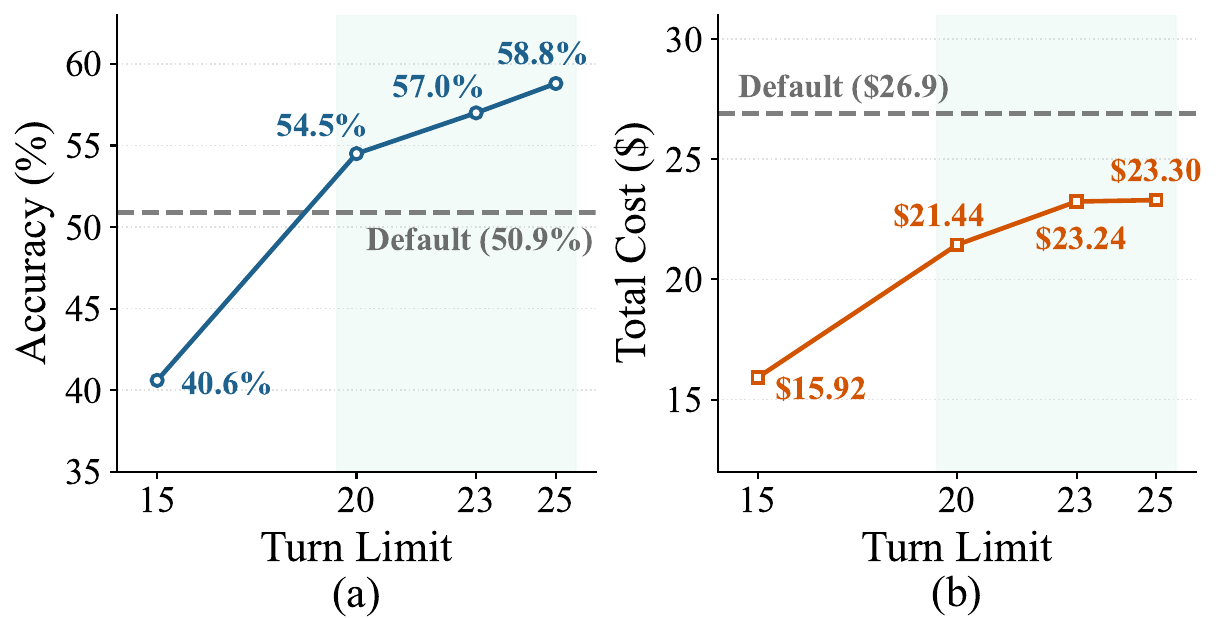}
    \caption{Effect of different turn limits on accuracy and cost.}
    \label{fig:turn_limit}
\end{figure}

\paragraph{Schema Routing Assessment}
We evaluate Schema Routing to verify if the router picks task-relevant services and cuts redundant description exposure. We use service-relevance reference labels generated by Claude-Sonnet-4.6 from task instructions and service descriptions. Independent human verification on 30 randomly sampled GAIA tasks shows strong agreement with these labels (Cohen's $\kappa = 0.905$). We report per-service F1 for the five services that the reference labels mark as relevant. The remaining services in the available set carry no positive label. As Table~\ref{tab:schema_quality} shows, GLM-5-powered schema routing attains 0.955 micro-F1 on GAIA, alongside 0.971 precision and 0.940 recall. High precision proves that irrelevant descriptions are rarely selected, and solid recall confirms that necessary services are rarely discarded.
We further analyze per-service performance. As Table~\ref{tab:schema_quality_per_tool} shows, Web Search and Web Fetch reach the highest F1 of 0.987, matching clear information-seeking demands. Image and Exec score lower because their relevance is less determined by the task text: image functions fit varied user goals, whereas execution services follow the agent's internal reasoning rather than the stated requirement.

\paragraph{Soft Turn Limit Effectiveness}
We analyze the effect of the invocation budget by varying $K$ on GAIA. As shown in Figure~\ref{fig:turn_limit}, 
the tested budgets reveal a trade-off between restricting execution cost and allowing sufficient exploration for task completion.
Over $K$ from 20 to 25, accuracy improves from 54.5\% to 58.8\%, above the default configuration (50.9\%), while the total cost stays below the default of \$26.9.
Notably, the improvement exhibits a smooth trend.
Increasing the interaction budget gradually enables the agent to gather additional evidence and improve solution quality, while the cost increase remains moderate.
These results indicate that soft turn limit 
provides effective control over excessive interactions while preserving the agent's ability to perform multi-step reasoning.

\begin{table*}[t]

\caption{Failure mode analysis of ToolRoute regression cases.}
\label{tab:failure_modes}

\centering
\small
\begin{tabular}{lccc}
\toprule
Failure Mode & \# Cases & Share & Examples \\
\midrule
Final-answer synthesis / normalization error
& 5 & 29.4\% 
& \texttt{50ad0280}, \texttt{bda648d7}, ... \\

Soft-limit evidence insufficiency
& 4 & 23.5\%
& \texttt{7673d772}, \texttt{42d4198c}, ... \\

Premature self-termination
& 3 & 17.6\%
& \texttt{56137764}, \texttt{a26649c6}, ... \\

Evidence selection or verification error
& 2 & 11.8\%
& \texttt{f0f46385}, \texttt{72c06643} \\

Observation handling issue
& 1 & 5.9\%
& \texttt{0b260a57} \\

Runtime-tool interaction issue
& 1 & 5.9\%
& \texttt{7dd30055} \\

Multimodal evidence extraction error
& 1 & 5.9\%
& \texttt{cca70ce6} \\

\midrule
Total & 17 & 100.0\% & \\
\bottomrule
\end{tabular}

\end{table*}

\paragraph{Extra Overhead Analysis}
We analyze the additional computational overhead introduced by ToolRoute. As shown in Table~\ref{tab:cost_breakdown}, the routing and anchoring modules introduce only \$0.53 additional cost, accounting for 2.47\% of the total execution cost. The majority of the cost comes from the agent answering process (97.53\%), which dominates autonomous execution.
These results indicate that ToolRoute is practical for AaaS deployment: it
adds a small cost that scales more slowly than the cost it removes.

\paragraph{Token and Interaction Breakdown}
We further analyze where ToolRoute achieves its gains. As shown in Table~\ref{tab:token_breakdown}, ToolRoute substantially reduces context overhead across multiple components. In particular, tool schema tokens decrease from 4723 to 911, corresponding to an over 80\% reduction, demonstrating the effectiveness of schema routing in removing irrelevant descriptions before execution. ToolRoute also reduces service response tokens and assistant output tokens.
The interaction statistics provide further insight into this improvement. ToolRoute reduces the number of exposed services from 18.8 to 4.1, while the number of invocations and model calls remains nearly unchanged. 
This indicates that ToolRoute does not simply shorten reasoning trajectories; instead, it improves service utilization efficiency by reducing unnecessary service exposure  while preserving the agent's reasoning process.

\paragraph{Failure Mode Analysis}
To understand the remaining challenges of ToolRoute, we analyze regression cases where ToolRoute underperforms the default agent. Specifically, we include tasks where ToolRoute fails while the default agent succeeds on the same task. Under this criterion, we identify 17 regression cases among 165 validation tasks. The statistic result is shown in Table~\ref{tab:failure_modes}.

The largest category is final-answer synthesis and normalization errors (29.4\%). These cases typically contain sufficient evidence, but the final response does not match benchmark requirements due to formatting issues, ordering mistakes, or semantically similar but incorrect outputs.
The second largest category is soft-limit evidence insufficiency (23.5\%). In these cases, the agent reaches the interaction boundary with incomplete evidence, highlighting the trade-off between efficiency and additional exploration. Another related category is premature self-termination (17.6\%), where the agent stops before collecting sufficient evidence even without reaching the explicit limit.
Evidence selection and verification errors account for 11.8\% of regressions. These cases show that while Salience Anchor improves access to important observations, downstream verification and reasoning remain necessary.
Overall, ToolRoute regressions are associated with evidence verification, termination decisions, and final answer synthesis.

\paragraph{Extension to Skill Routing}
We further investigate whether Schema Routing generalizes beyond per-call
service selection. Specifically, we reuse the same routing module in OpenCode and replace the routing target service descriptions with skill descriptions, without modifying the routing architecture.
As shown in Table~\ref{tab:skill_routing}, adding skills improves the agent accuracy from 49.7\% to 61.2\%, demonstrating the benefit of providing additional capabilities. However, naively exposing all available skills introduces substantial context overhead, increasing the average input tokens from 312K to 479K and the cost from \$31.40 to \$48.99. With schema routing applied to skills, the agent selects only 2.1 relevant skills on average, reducing input tokens and cost by 24.4\% and 24.2\%, respectively, while further improving accuracy to 64.2\%.
These results suggest that the contextual routing principle behind ToolRoute is not limited to a single service call, but can also manage higher-level capability descriptions such as skills.

\section{Conclusion}

We present ToolRoute, a training-free AaaS runtime middleware
integrating task-relevant service selection, observation
recaps, and invocation budget control. These components respectively manage service exposure, evidence
accessibility, and trajectory growth. Our empirical study characterizes their
individual and combined effects on the three QoS attributes of a session.
ToolRoute reduces execution cost in most settings while generally maintaining or improving accuracy.
Cross-model and skill-level routing experiments show that it holds across different auxiliary models and routing granularities.

\section{Limitations and Future Work}

ToolRoute has several limitations. One-shot Schema
Routing may exclude services needed later in a task, while
Salience Anchor adds context and auxiliary-model overhead
without guaranteeing better evidence use. Soft Turn Limit
can also stop exploration before sufficient evidence has
been collected. Besides, the budget $K$ carries no derivation rule: it is a single scalar exposed to
the operator, and we report its effect as a trade-off between accuracy and
cost. Their benefits therefore depend on the
runtime, task, and component configuration. Future work
will explore dynamic tool reselection, selective recap
injection, and evidence-aware stopping criteria.

\bibliographystyle{IEEEtran}
\bibliography{ref}

@misc{claudecode,
author = {Anthropic},
license = {MIT},
title = {Claude Code Docs},
url = {https://code.claude.com/docs/en/overview},
year = {2025}
}

@misc{opencode,
author = {OpenCode Team},
license = {MIT},
title = {OpenCode - The open source AI coding agent},
url = {https://github.com/anomalyco/opencode},
year = {2025}
}

@misc{openclaw,
    title={OpenClaw - Personal AI Assistant},
    author={OpenClaw Team},
    url = {https://github.com/openclaw/openclaw},
    year={2026}
}

@inproceedings{routellm,
  title={{RouteLLM}: Learning to route {LLMs} with preference data},
  author={Ong, Isaac and Almahairi, Amjad and Wu, Vincent and Chiang, Wei-Lin and Wu, Tianhao and Gonzalez, Joseph E and Kadous, M Waleed and Stoica, Ion},
  booktitle={Proceedings of the 13th International Conference on Learning Representations (ICLR)},
  year={2025}
}

@inproceedings{routerdc,
  title={{RouterDC}: Query-based router by dual contrastive learning for assembling large language models},
  author={Chen, Shuhao and Jiang, Weisen and Lin, Baijiong and Kwok, James and Zhang, Yu},
  booktitle={Proceedings of the 38th Conference on Neural Information Processing Systems (NeurIPS)},
  year={2024}
}

@inproceedings{zooter,
  title={Routing to the expert: Efficient reward-guided ensemble of large language models},
  author={Lu, Keming and Yuan, Hongyi and Lin, Runji and Lin, Junyang and Yuan, Zheng and Zhou, Chang and Zhou, Jingren},
  booktitle={Proceedings of the 2024 Conference of the North American Chapter of the Association for Computational Linguistics: Human Language Technologies (NAACL)},
  year={2024}
}

@misc{clawrouter,
    title={The LLM router built for autonomous agents},
    author={BlockRunAI},
    url = {https://github.com/BlockRunAI/ClawRouter},
    year={2026}
}

@inproceedings{promptcompression,
  title={Prompt compression for large language models: A survey},
  author={Li, Zongqian and Liu, Yinhong and Su, Yixuan and Collier, Nigel},
  booktitle={Proceedings of the 2025 Conference of the Nations of the Americas Chapter of the Association for Computational Linguistics: Human Language Technologies (NAACL) (Volume 1: Long Papers)},
  pages={7182--7195},
  year={2025}
}

@inproceedings{lightrag,
  title={LightRAG: Simple and fast retrieval-augmented generation},
  author={Guo, Zirui and Xia, Lianghao and Yu, Yanhua and Ao, Tu and Huang, Chao},
  booktitle={Findings of the Association for Computational Linguistics: EMNLP 2025},
  year={2025}
}

@article{ragcache,
  title={Ragcache: Efficient knowledge caching for retrieval-augmented generation},
  author={Jin, Chao and Zhang, Zili and Jiang, Xuanlin and Liu, Fangyue and Liu, Shufan and Liu, Xuanzhe and Jin, Xin},
  journal={ACM Transactions on Computer Systems},
  volume={44},
  number={1},
  pages={1--27},
  year={2025},
  publisher={ACM New York, NY}
}

@inproceedings{amem,
  title={A-Mem: Agentic memory for LLM agents},
  author={Xu, Wujiang and Liang, Zujie and Mei, Kai and Gao, Hang and Tan, Juntao and Zhang, Yongfeng},
  booktitle={Proceedings of the 39th Conference on Neural Information Processing Systems (NeurIPS)},
  year={2025}
}

@inproceedings{hiagent,
  title={HiAgent: Hierarchical working memory management for solving long-horizon agent tasks with large language model},
  author={Hu, Minqian and others},
  booktitle={Proceedings of the 63rd Annual Meeting of the Association for Computational Linguistics (ACL)},
  year={2025}
}

@inproceedings{gaia,
  title={Gaia: a benchmark for general ai assistants},
  author={Mialon, Gr{\'e}goire and Fourrier, Cl{\'e}mentine and Wolf, Thomas and LeCun, Yann and Scialom, Thomas},
  booktitle={International Conference on Learning Representations (ICLR)},
  volume={2024},
  pages={9025--9049},
  year={2024}
}

@article{kinniment2023evaluating,
  title={Evaluating language-model agents on realistic autonomous tasks},
  author={Kinniment, Megan and Sato, Lucas Jun Koba and Du, Haoxing and Goodrich, Brian and Hasin, Max and Chan, Lawrence and Miles, Luke Harold and Lin, Tao R and Wijk, Hjalmar and Burget, Joel and others},
  journal={arXiv:2312.11671},
  year={2023}
}

@article{trajectory_reduction,
  title={Reducing cost of llm agents with trajectory reduction},
  author={Xiao, Yuan-An and Gao, Pengfei and Peng, Chao and Xiong, Yingfei},
  journal={Proceedings of the ACM on Software Engineering},
  volume={3},
  year={2026}
}

@inproceedings{complexity_trap,
  title={The Complexity Trap: Simple Observation Masking Is as Efficient as LLM Summarization for Agent Context Management},
  author={Lindenbauer, Tobias and Slinko, Igor and Felder, Ludwig and Bogomolov, Egor and Zharov, Yaroslav},
  booktitle={NeurIPS 2025 Fourth Workshop on Deep Learning for Code},
  year={2025}
}

@software{harbor,
author = {{Harbor Framework Team}},
title = {{Harbor: A framework for evaluating and optimizing agents and models in container environments}},
year = {2026},
version = {v0.16.1},
doi = {10.5281/zenodo.20953922},
url = {https://doi.org/10.5281/zenodo.20953922}
}

@inproceedings{lingua,
  title={Llmlingua: Compressing prompts for accelerated inference of large language models},
  author={Jiang, Huiqiang and Wu, Qianhui and Lin, Chin-Yew and Yang, Yuqing and Qiu, Lili},
  booktitle={Proceedings of the 2023 Conference on Empirical Methods in Natural Language Processing (EMNLP)},
  pages={13358--13376},
  year={2023}
}

@article{caveagent,
  title={CaveAgent: Transforming LLMs into stateful runtime operators},
  author={Ran, Maohao and Wan, Zhenglin and Lin, Cooper and Zhang, Yanting and Xin, Hongyu and Fan, Hongwei and Xu, Yibo and Luo, Beier and Zhou, Yaxin and Zhao, Wangbo and others},
  journal={arXiv:2601.01569},
  year={2026}
}

@article{agentlibos,
  title={Agent libOS: A Library-OS-Inspired Runtime for Long-Running, Capability-Controlled LLM Agents},
  author={Zhang, Yingqi},
  journal={arXiv:2606.03895},
  year={2026}
}

@misc{terminalbench,
      title={Terminal-Bench: A Benchmark for AI Agents in Terminal Environments}, 
      url={https://github.com/laude-institute/terminal-bench}, 
      author={The Terminal-Bench Team}, year={2025}}

@inproceedings{
    swebench,
    title={{SWE}-bench: Can Language Models Resolve Real-world Github Issues?},
    author={Carlos E Jimenez and John Yang and Alexander Wettig and Shunyu Yao and Kexin Pei and Ofir Press and Karthik R Narasimhan},
    booktitle={The Twelfth International Conference on Learning Representations (ICLR)},
    year={2024},
    url={https://openreview.net/forum?id=VTF8yNQM66}
}

@article{glm,
  title={Glm-5: from vibe coding to agentic engineering},
  author={Zeng, Aohan and Lv, Xin and Hou, Zhenyu and Du, Zhengxiao and Zheng, Qinkai and Chen, Bin and Yin, Da and Ge, Chendi and Huang, Chenghua and Xie, Chengxing and others},
  journal={arXiv:2602.15763},
  year={2026}
}

@article{deepseek,
  title={Deepseek-v3. 2: Pushing the frontier of open large language models},
  author={Liu, Aixin and Mei, Aoxue and Lin, Bangcai and Xue, Bing and Wang, Bingxuan and Xu, Bingzheng and Wu, Bochao and Zhang, Bowei and Lin, Chaofan and Dong, Chen and others},
  journal={arXiv:2512.02556},
  year={2025}
}

@misc{hy3,
author = {Tencent},
license = {Apache-2.0},
title = {Hy3 (295B A21B), a leading reasoning and agent model in its size, with great cost efficiency.},
url = {https://github.com/Tencent-Hunyuan/Hy3},
year = {2026}
}

@misc{qwen3.5,
author = {QwenTeam},
license = {Apache-2.0},
title = {Qwen3.5: Towards Native Multimodal Agents.},
url = {https://qwen.ai/blog?id=qwen3.5},
year = {2026}
}

@inproceedings{toolllm,
  title={Toolllm: Facilitating large language models to master 16000+ real-world apis},
  author={Qin, Yujia and Liang, Shihao and Ye, Yining and Zhu, Kunlun and Yan, Lan and Lu, Yaxi and Lin, Yankai and Cong, Xin and Tang, Xiangru and Qian, Bill and others},
  booktitle={The Twelfth International Conference on Learning Representations (ICLR)},
  year={2023}
}

@inproceedings{arc,
  title={ARC: Active and Reflection-driven Context Management for Long-Horizon Information Seeking Agents},
  author={Yao, Yilun and Huang, Shan and Dai, Elsie and Tan, Zhewen and Duan, Zhenyu and Jia, Shousheng and Jiang, Yanbing and Yang, Tong},
  booktitle={Findings of the Association for Computational Linguistics: ACL 2026},
  pages={18644--18659},
  year={2026}
}

@inproceedings{routemoa,
  title={RouteMoA: Dynamic Routing without Pre-Inference Boosts Efficient Mixture-of-Agents},
  author={Wang, Jize and Wu, Han and You, Zhiyuan and Song, Yiming and Wang, Yijun and Shan, Zifei and Li, Yining and Zhang, Songyang and Le, Xinyi and Chen, Cailian and others},
  booktitle={Proceedings of the 64th Annual Meeting of the Association for Computational Linguistics (ACL) (Volume 1: Long Papers) },
  pages={12190--12208},
  year={2026}
}

@inproceedings{masrouter,
  title={Masrouter: Learning to route llms for multi-agent systems},
  author={Yue, Yanwei and Zhang, Guibin and Liu, Boyang and Wan, Guancheng and Wang, Kun and Cheng, Dawei and Qi, Yiyan},
  booktitle={Proceedings of the 63rd Annual Meeting of the Association for Computational Linguistics (ACL) (Volume 1: Long Papers)},
  pages={15549--15572},
  year={2025}
}

@inproceedings{agentix,
  title={Agentix: An Efficient Serving Engine for $\{$LLM$\}$ Agents as General Programs},
  author={Luo, Michael and Shi, Xiaoxiang and Cai, Colin and Zhang, Tianjun and Wong, Justin and Wang, Yichuan and Wang, Chi and Huang, Yanping and Chen, Zhifeng and Gonzalez, Joseph E and others},
  booktitle={23rd USENIX Symposium on Networked Systems Design and Implementation (NSDI)},
  pages={2443--2459},
  year={2026}
}

@inproceedings{agencybench,
  title={Agencybench: Benchmarking the frontiers of autonomous agents in 1m-token real-world contexts},
  author={Li, Keyu and Shi, Junhao and Xiao, Yang and Jiang, Mohan and Sun, Jie and Wu, Yunze and Fu, Dayuan and Xia, Shijie and Cai, Xiaojie and Xu, Tianze and others},
  booktitle={Proceedings of the 64th Annual Meeting of the Association for Computational Linguistics (ACL) (Volume 1: Long Papers)},
  pages={7422--7440},
  year={2026}
}

@inproceedings{helmet,
  title={HELMET: How to evaluate long-context models effectively and thoroughly},
  author={Yen, Howard and Gao, Tianyu and Hou, Minmin and Ding, Ke and Fleischer, Daniel and Izsak, Peter and Wasserblat, Moshe and Chen, Danqi},
  booktitle={The Thirteenth International Conference on Learning Representations (ICLR)},
  year={2025}
}

@inproceedings{recovery,
  title={Hell or High Water: Evaluating Agentic Recovery from External Failures},
  author={Wang, Andrew and Hager, Sophia and Asija, Adi and Khashabi, Daniel and Andrews, Nicholas},
  booktitle={Second Conference on Language Modeling (COLM)},
  year={2025}
}

@inproceedings{effectivecontext,
  title={Why does the effective context length of llms fall short?},
  author={An, Chenxin and Zhang, Jun and Zhong, Ming and Li, Lei and Gong, Shansan and Luo, Yao and Xu, Jingjing and Kong, Lingpeng},
  booktitle={International Conference on Learning Representations (ICLR)},
  volume={2025},
  pages={54791--54810},
  year={2025}
}

@article{cost,
  title={The cost of dynamic reasoning: Demystifying ai agents and test-time scaling from an ai infrastructure perspective},
  author={Kim, Jiin and Shin, Byeongjun and Chung, Jinha and Rhu, Minsoo},
  journal={arXiv:2506.04301},
  year={2025}
}

@inproceedings{chain,
  title={Chain of agents: Large language models collaborating on long-context tasks},
  author={Zhang, Yusen and Sun, Ruoxi and Chen, Yanfei and Pfister, Tomas and Zhang, Rui and Ar{\i}k, Sercan {\"O}},
  booktitle={Advances in Neural Information Processing Systems (NeurIPS)},
  volume={37},
  pages={132208--132237},
  year={2024}
}

@article{bm25,
  title={The probabilistic relevance framework: BM25 and beyond},
  author={Robertson, Stephen and Zaragoza, Hugo},
  journal={Foundations and trends{\textregistered} in information retrieval},
  volume={4},
  number={1-2},
  pages={1--174},
  year={2009},
  publisher={Emerald Publishing Limited}
}

@article{bge_m3,
  title={M3-Embedding: Multi-linguality, multi-functionality, multi-granularity text embeddings through self-knowledge distillation},
  author={Multi-Granularity, Multi-Linguality Multi-Functionality},
  journal={arXiv preprint arXiv:2402.03216},
  year={2024}
}

@article{kagraph,
  title={KA-Graph: Knowledge-Aware Orchestration for Industrial Agent Services Under Knowledge Asymmetry},
  author={Zuo, Tian-Yu and Li, Pan and Di, Kai and Lin, Junxiong and Jiang, Yichuan},
  journal={IEEE Transactions on Services Computing},
  year={2026},
  publisher={IEEE}
}

@article{asc,
  title={Agentic services computing},
  author={Deng, Shuiguang and Zhao, Hailiang and Wang, Ziqi and Qian, Wenzhuo and Ao, Xiang and Cheng, Guanjie and Yin, Jianwei and Zomaya, Albert Y and Dustdar, Schahram},
  journal={arXiv preprint arXiv:2509.24380},
  year={2025}
}

@article{zeng2004,
  title={QoS-aware middleware for web services composition},
  author={Zeng, Liangzhao and Benatallah, Boualem and Ngu, Anne HH and Dumas, Marlon and Kalagnanam, Jayant and Chang, Henry},
  journal={IEEE Transactions on software engineering},
  volume={30},
  number={5},
  pages={311--327},
  year={2004},
  publisher={IEEE}
}

@article{retrospective,
  title={Qos-aware service composition: A retrospective},
  author={Zeng, Liangzhao and Benatallah, Boualem and Dumas, Marlon and Kalagnanam, Jayant and Ngu, Anne HH},
  journal={IEEE Transactions on Software Engineering},
  volume={51},
  number={3},
  pages={836--841},
  year={2025},
  publisher={IEEE}
}

@inproceedings{zheng2009,
  title={A QoS-aware fault tolerant middleware for dependable service composition},
  author={Zheng, Zibi and Lyu, Michael R},
  booktitle={2009 IEEE/IFIP International Conference on Dependable Systems \& Networks},
  pages={239--248},
  year={2009},
  organization={IEEE}
}

@article{plantwin,
  title={PlanTwin: privacy-preserving planning abstractions for cloud-assisted LLM agents},
  author={Yu, Guangsheng and Wang, Qin and Lang, Rui and Su, Shuai and Wang, Xu},
  journal={IEEE Transactions on Services Computing},
  year={2026},
  publisher={IEEE}
}

@article{lmsr,
  title={LMSR: LLM-enhanced Multi-perspective Service Feature Learning for Web API Recommendation},
  author={Yang, Song and Zou, Guobing and Hu, Shengxiang and Pang, Shengye and Gan, Yanglan and Zhang, Bofeng and Chen, Yixin},
  journal={IEEE Transactions on Services Computing},
  year={2026},
  publisher={IEEE}
}

@article{skillselect,
  title={SkillSelect-Serve: Budget-Controllable and QoS-Aware Skill Service Recommendation and Composition for Small LLM Agents},
  author={Zheng, Jingyuan and Wang, Dongjing and Zhang, Xin and Huang, Butian and Zhang, Haiping and Yu, Dongjin and Deng, Shuguang},
  journal={arXiv preprint arXiv:2607.00011},
  year={2026}
}

@article{mars,
  title={Mars: A multi-agent collaborative reasoning framework for service recommendation},
  author={Liu, Mingyi and Yin, Zijie and Tian, Congcong and Yu, Shuang and Cai, Taotao and Xu, Zhihui and Wang, Zhongjie},
  journal={IEEE Transactions on Services Computing},
  year={2026},
  publisher={IEEE}
}

@article{csbr,
  title={CSBR: A compositional semantics-based service bundle recommendation approach for mashup development},
  author={Gu, Qi and Cao, Jian and Liu, Yancen},
  journal={IEEE Transactions on Services Computing},
  volume={15},
  number={6},
  pages={3170--3183},
  year={2021},
  publisher={IEEE}
}

\vfill

\newpage

\appendix

\setcounter{figure}{3}
\setcounter{table}{11}

\subsection{Soft Turn Limit Budget}
\label{app:budget}

Table~\ref{tab:turn_limits} lists the budget $K$ used for each runtime and
benchmark. The value is fixed before evaluation and held constant across all
tasks within a setting. Settings differ because the two benchmark families
differ in how much exploration a task needs: tasks in Terminal-Bench and
SWE-Verified routinely require dozens of invocations to inspect a repository
and run tests, whereas GAIA tasks are mostly short retrieval chains.

\subsection{Prompts}
\label{app:prompts}

Figs.~\ref{fig:routing_prompt}, \ref{fig:anchor_prompt}, and
\ref{fig:limit_prompt} give the three prompts, all used with temperature 0.
The routing prompt returns a JSON array of service names and is instantiated
per runtime: the list of available services and their one-line descriptions
come from the runtime under evaluation, while the decision rules and the
examples are shared across runtimes. The task instruction is truncated to its
first 800 characters, which bounds the routing cost while covering the request
in all evaluated tasks. The anchor prompt receives the current search target,
the invoked service, and the response, and returns the recap text with no
additional output. Its output length is capped at 2000 tokens. The synthesis
prompt is returned as blocking feedback
when the agent attempts a service invocation after exhausting
the budget. Subsequent invocation attempts remain blocked.

\subsection{Model prices}
\label{app:prices}

Table~\ref{tab:model_pricing} lists the input and output prices used in every
cost calculation, in USD per million tokens, taken from the public OpenRouter~\footnote{https://openrouter.ai/}. The per-token prices $P_{\mathrm{in}}$ and
$P_{\mathrm{out}}$ are these values divided by
$10^{6}$.

\subsection{Bootstrap Confidence Intervals}
\label{app:bootstrap}

All accuracy intervals reported in this paper are task-level percentile
bootstrap intervals. For a condition with $n$ evaluated tasks we resample the
$n$ per-task outcomes with replacement $B=100{,}000$ times, recompute accuracy
on each resample, and report the 2.5th and 97.5th percentiles. The seed is
20261206 and is reset independently for each condition.

\subsection{Case Study}

We present a case study to illustrate how the three components of ToolRoute
jointly improve agent execution. The example is selected from GAIA
(task ID: \texttt{8b3379c0}), which requires multi-hop information retrieval
and reasoning over external sources.

\paragraph{Task Description}

The task asks:

\begin{quote}
What is the maximum length in meters of \#9 in the first National Geographic
short on YouTube that was ever released according to the Monterey Bay Aquarium
website? Just give the number.
\end{quote}

The gold answer is \textbf{1.8}. Solving this task requires two steps:
(1) identifying the animal ranked ninth in the first National Geographic
YouTube Short, and (2) retrieving the animal's maximum length from the
Monterey Bay Aquarium website.

\paragraph{Effect of Schema Routing}

Without schema routing, the default agent receives all 19 tool schemas in
each interaction, resulting in 19,300 tool schema characters being repeatedly
included in the context. In contrast, ToolRoute identifies that only
\texttt{web\_search} and \texttt{web\_fetch} are required for this task,
reducing the exposed schema size to 1,350 characters.

This reduction decreases irrelevant tool choices and allows the agent to focus
on the information retrieval process. In this case, schema routing reduces the
tool schema overhead by approximately 93\% while preserving the tools required
for solving the task.

\paragraph{Effect of Salience Anchor}

During execution, ToolRoute triggers salience anchoring 16 times. One
representative example is a web retrieval step that returns 37,072 characters
from a HuggingFace dataset page. 
The anchor model generates a compact recap while retaining the original observation, allowing the agent to identify the
key fact that the ninth animal in the National Geographic Short is the
Blacktip Reef Shark.
The agent then retrieves the corresponding Monterey Bay Aquarium entry and
obtains the correct maximum length of 1.8 meters. In contrast, the default
trajectory accumulates large amounts of duplicated search results without
compression, making it harder to preserve important intermediate evidence and
eventually leading to an incorrect hypothesis about the target animal.

\paragraph{Effect of Turn Limit}

For this setting, ToolRoute applies a tool-call budget of 20. The successful trajectory reaches the budget of 20 tool calls.

The default agent performs 44 tool calls and repeatedly issues similar queries
such as ``first/oldest/earliest National Geographic short''. This extended
exploration fails to converge to the correct entity and eventually produces an
incorrect answer. In comparison, ToolRoute follows a more focused retrieval
trajectory and reaches the correct answer with fewer interactions.

\paragraph{Trajectory Comparison}

The successful ToolRoute trajectory follows a focused retrieval process:

\begin{verbatim}
web_search
  -> identify National Geographic Short
web_search/web_fetch
  -> locate ranked animal information
salience anchor
  -> extract "Blacktip Reef Shark" as
  the #9 animal
web_search/web_fetch
  -> retrieve Monterey Bay Aquarium 
  entry
answer: 1.8
\end{verbatim}

In contrast, the default trajectory contains repeated searches over similar
queries, accumulates redundant observations, and eventually follows an
incorrect entity hypothesis:

\begin{verbatim}
Repeated web searches
  -> accumulated redundant observations
  -> incorrect target animal hypothesis
  -> failure
\end{verbatim}

\paragraph{Summary}
This case illustrates execution under the combined
configuration.
These components reduce the
total token consumption from 1.14M to 301K (73\% reduction) while improving
the final answer correctness on this multi-hop retrieval task.

\begin{table}[htbp]
\caption{Turn limits used in different AaaS runtime and benchmark settings.}
\label{tab:turn_limits}
\centering
\small
\begin{tabular}{l|ccc}
\toprule
Runtime & GAIA & Terminal-Bench & SWE-Verified \\
\midrule
OpenClaw & 20 & 35 & 35 \\
OpenCode & 16 & 80 & 31 \\
Claude Code & 22 & 60 & 64 \\
\bottomrule
\end{tabular}

\end{table}

\begin{table}[htbp]

\caption{Model pricing used for cost calculation. Prices are reported in USD per million tokens.}
\label{tab:model_pricing}
\centering
\small
\setlength{\tabcolsep}{4pt}
\begin{tabular}{lcc}
\toprule
Model & Input (\$/M tokens) & Output (\$/M tokens) \\
\midrule
DeepSeek-V3.2 & 0.2288 & 0.3432 \\
GLM-5 & 0.6000 & 1.9200 \\
Qwen3.5-27B & 0.1950 & 1.5600 \\
HY3 & 0.1400 & 0.5800 \\
\bottomrule
\end{tabular}

\end{table}

\begin{table}[htbp]
\caption{Accuracy results with 95\% task-level percentile
bootstrap confidence intervals, computed using 100,000
resamples with seed 20261206 reset independently for each
condition.}
\label{tab:accuracy_bootstrap}
\setlength{\tabcolsep}{4pt}
\centering
\resizebox{0.49\textwidth}{!}{
\begin{tabular}{l|c|c|c}
\toprule
\multirow{2}{*}{Method}
& GAIA
& Terminal Bench
& SWE-Verified Easy100 \\
& Acc (\%) ($n=165$)
& Acc (\%) ($n=89$)
& Acc (\%) ($n=100$) \\
\midrule

OpenClaw
& 50.9 [43.0, 58.8]
& 19.1 [11.2, 28.1]
& 46.0 [36.0, 56.0] \\

+ ToolRoute
& \textbf{54.5 [46.7, 62.4]}
& \textbf{32.6 [23.6, 42.7]}
& \textbf{66.0 [57.0, 75.0]} \\
\midrule

OpenCode
& 49.7 [41.8, 57.6]
& 30.3 [21.3, 40.4]
& \textbf{79.0 [71.0, 87.0]} \\

+ ToolRoute
& \textbf{57.6 [50.3, 64.8]}
& \textbf{41.6 [31.5, 51.7]}
& 78.0 [70.0, 86.0] \\
\midrule

Claude Code
& 48.5 [40.6, 56.4]
& 40.4 [30.3, 50.6]
& \textbf{86.0 [79.0, 92.0]} \\

+ ToolRoute
& \textbf{50.9 [43.0, 58.8]}
& \textbf{43.8 [33.7, 53.9]}
& \textbf{86.0 [79.0, 92.0]} \\

\bottomrule
\end{tabular}
}

\end{table}

\begin{table}[htbp]
\caption{Generalization of schema routing from services to skills on GAIA.
Accuracy values are reported with 95\% bootstrap confidence intervals,
computed using 100,000 resamples with seed 20261206
reset independently for each condition.}
\label{tab:skill_routing}
\centering
\small
\setlength{\tabcolsep}{8pt}
\begin{tabular}{lc}
\toprule
Method
& Acc (\%) ($n=165$)\\
\midrule

OpenCode
& 49.7 [41.8, 57.6]\\

OpenCode + Skill
& 61.2 [53.9, 68.5]\\

OpenCode + Skill + SkillRoute
& \textbf{64.2 [57.0, 71.5]}\\

\bottomrule
\end{tabular}

\end{table}

\begin{table}[htbp]
\caption{Execution comparison between the default agent and ToolRoute on a GAIA case study.}
\label{tab:case_study_result}
\centering
\small
\begin{tabular}{lcc}
\toprule
 & Default & ToolRoute \\
\midrule
Answer & Incorrect & Correct (1.8) \\
Tool calls & 44 & 20 \\
Turns & 977 & 218 \\
Total tokens & 1,137,004 & 301,474 \\
Tool result characters & 2,323,746 & 783,977 \\
Tool schema characters & 19,300 & 1,350 \\
Compression events & 0 & 16 \\
\bottomrule
\end{tabular}

\end{table}

\begin{table*}[htbp]

\caption{Results across different model combinations on
OpenClaw and GAIA. The validation set contains 165 tasks,
including 53 L1, 86 L2, and 26 L3 tasks. Accuracy values
are reported with 95\% task-level percentile bootstrap
confidence intervals in brackets, computed using 100,000
resamples with seed 20261206 reset independently for each
condition. Overall accuracy is bootstrapped over all tasks,
while level-specific accuracies are bootstrapped within
each level.}
\label{tab:cross_model_bootstrap}
\centering
\small
\setlength{\tabcolsep}{4pt}
\begin{tabular}{l|ll|cccc}
\toprule
Method & Routing & Anchor
& Acc (\%) ($n=165$)
& L1 Acc ($n=53$)
& L2 Acc ($n=86$)
& L3 Acc ($n=26$)\\
\midrule

OpenClaw & --- & ---
& 50.9 [43.0, 58.8]
& 60.4 [47.2, 73.6]
& 52.3 [41.9, 62.8]
& 26.9 [11.5, 46.2]\\

\midrule

\multirow{3}{*}{+ ToolRoute}
& GLM-5 & DeepSeek-V3.2
& 54.5 [46.7, 62.4]
& 64.2 [50.9, 77.4]
& 55.8 [45.3, 66.3]
& 30.8 [15.4, 50.0]\\

& HY3 & Qwen3.5-27B
& 55.2 [47.3, 63.0]
& 60.4 [47.2, 73.6]
& \textbf{57.0 [46.5, 67.4]}
& 38.5 [19.2, 57.7]\\

& GLM-5 & Qwen3.5-27B
& \textbf{58.2 [50.3, 65.5]}
& \textbf{67.9 [54.7, 79.2]}
& \textbf{57.0 [46.5, 67.4]}
& \textbf{42.3 [23.1, 61.5]}\\

\bottomrule
\end{tabular}

\end{table*}

\begin{table*}[htbp]
\caption{Ablation study of ToolRoute on OpenClaw and GAIA.
The validation set contains 165 tasks, including 53 L1, 86 L2, and 26 L3
tasks. Accuracy values are reported with 95\% task-level bootstrap confidence
intervals in brackets, computed using 100,000
resamples with seed 20261206 reset independently for each
condition.}
\label{tab:ablation_bootstrap}
\centering
\small
\setlength{\tabcolsep}{4pt}
\begin{tabular}{l|l|cccc}
\toprule
& Configuration
& Acc (\%) ($n=165$)
& L1 Acc ($n=53$)
& L2 Acc ($n=86$)
& L3 Acc ($n=26$)\\
\midrule

Baseline & OpenClaw
& 50.9 [43.0, 58.8]
& 60.4 [47.2, 73.6]
& 52.3 [41.9, 62.8]
& 26.9 [11.5, 46.2]\\

\midrule

\multirow{6}{*}{Ablation}
& Routing only
& 53.9 [46.1, 61.8]
& 67.9 [54.7, 79.2]
& 52.3 [41.9, 62.8]
& 30.8 [15.4, 50.0]\\

& Anchor only
& 36.4 [29.1, 43.6]
& 52.8 [39.6, 66.0]
& 34.9 [25.6, 45.3]
& 7.7 [0.0, 19.2]\\

& Limit only
& 32.1 [24.8, 39.4]
& 32.1 [20.8, 45.3]
& 31.4 [22.1, 41.9]
& 34.6 [15.4, 53.8]\\

& Routing + Anchor
& 47.9 [40.0, 55.8]
& 54.7 [41.5, 67.9]
& 48.8 [38.4, 59.3]
& 30.8 [15.4, 50.0]\\

& Routing + Limit
& 47.3 [39.4, 55.2]
& 60.4 [47.2, 73.6]
& 45.3 [34.9, 55.8]
& 26.9 [11.5, 46.2]\\

& Anchor + Limit
& 51.5 [43.6, 59.4]
& 60.4 [47.2, 73.6]
& 54.7 [44.2, 65.1]
& 23.1 [7.7, 38.5]\\

\midrule

Full & ToolRoute
& 54.5 [46.7, 62.4]
& 64.2 [50.9, 77.4]
& 55.8 [45.3, 66.3]
& 30.8 [15.4, 50.0]\\

\bottomrule
\end{tabular}

\end{table*}

\begin{table*}[htbp]
\caption{Accuracy of tool selection methods on OpenClaw and
GAIA, with 95\% task-level percentile bootstrap confidence
intervals in brackets. Intervals are computed using 100,000
resamples with seed 20261206 reset independently for each
condition.}
\label{tab:routing_comparison_bootstrap}
\centering
\small
\setlength{\tabcolsep}{6pt}
\begin{tabular}{l|cccc}
\toprule
Method
& Acc (\%) ($n=165$)
& L1 Acc ($n=53$)
& L2 Acc ($n=86$)
& L3 Acc ($n=26$) \\
\midrule

OpenClaw
& 50.9 [43.0, 58.8]
& 60.4 [47.2, 73.6]
& 52.3 [41.9, 62.8]
& 26.9 [11.5, 46.2] \\

+ BM25
& 38.8 [31.5, 46.1]
& 49.1 [35.8, 62.3]
& 37.2 [26.7, 47.7]
& 23.1 [7.7, 38.5] \\

+ Embedding
& 41.2 [33.9, 48.5]
& 45.3 [32.1, 58.5]
& 40.7 [30.2, 51.2]
& \textbf{34.6 [15.4, 53.8]} \\

+ Schema Routing (Ours)
& 53.9 [46.1, 61.8]
& \textbf{67.9 [54.7, 79.2]}
& 52.3 [41.9, 62.8]
& 30.8 [15.4, 50.0] \\

+ ToolRoute (Ours)
& \textbf{54.5 [46.7, 62.4]}
& 64.2 [50.9, 77.4]
& \textbf{55.8 [45.3, 66.3]}
& 30.8 [15.4, 50.0] \\

\bottomrule
\end{tabular}

\end{table*}

\begin{figure}[htbp]
\begin{promptbox}
Current search target: \{query\}

Tool call: \{tool\_name\}

Compress the following tool output. Prioritize information relevant to the search target.
Preserve all specific numbers, dates, names, locations, URLs, and key facts.
Remove formatting artifacts, metadata, redundant content, and information unrelated to the search target.
Return only the compressed content without any explanation.

Tool output:
\{tool\_result\}
\end{promptbox}
\caption{Salience Anchor prompt.}
\label{fig:anchor_prompt}

\end{figure}

\begin{figure}[htbp]
\begin{promptbox}
Tool call limit of \{toolCallLimit\} reached.
You have used \{toolCallCount\} tools so far.
Stop calling tools and provide your final answer based on
the information gathered so far.
\end{promptbox}
\caption{Soft Turn Limit prompt.}
\label{fig:limit_prompt}

\end{figure}

\begin{figure*}[htbp]
\begin{promptbox}
You are a tool-selection classifier for an AI agent that runs inside a
container with access to a codebase or task environment. Given the task instruction,
output the tools the agent will need — only exclude tools you are certain are not
required. If you are unsure whether a tool is needed, include it.

Available tools:\\
  "read"       — Read files from disk \\
  "write"      — Write or create files \\
  "edit"       — Edit existing files (find-and-replace) \\
  "exec"       — Run shell/bash commands \\
  "image"      — View or analyze an attached image file\\
  "web\_search" — Search the web for external information\\
  "web\_fetch"  — Fetch and read a URL / web page\\
  "subagents"  — Spawn and coordinate multiple subagent sessions in parallel\\

\#\# Decision rules\\

\#\#\# exec\\
Include "exec" when the task involves: \\
Running, testing, or building code; Executing shell commands or scripts; Verifying a fix by running tests; Any terminal/command-line operation; Default: INCLUDE for code fix, shell task, or any task with a runnable artifact.\\

\#\#\# read / edit / write\\
Include these when the task involves an existing codebase or files on disk:\\
Bug fix or code change → always include "read" + "edit"; Creating new files → include "write"; Reading config, logs, or data files → include "read"; Default: INCLUDE "read" + "edit" for any software or file task.\\

\#\#\# web\_search / web\_fetch\\
Include BOTH together ONLY when the task requires fetching information that is
not present in the local environment and cannot be inferred from training data:\\
Looking up a specific person, event, date, ranking, award, or niche fact; Verifying a claim that requires external confirmation; Retrieving a document from a URL mentioned in the task; Do NOT include for: code tasks, shell tasks, math, logic, or any task where all needed information is either in the task text or in the local filesystem; Rule: never include one of web\_search/web\_fetch without the other.\\

\#\#\# image\\
Include only if the task explicitly involves an attached image file to analyze.\\

\#\#\# subagents\\
Include ONLY if the task explicitly involves spawning or coordinating multiple concurrent agent sessions in parallel.\\

\#\#\# [] (empty — no tools needed)\\
Return [] ONLY when the answer requires no external lookup, no file access, AND
no non-trivial computation: simple one-step arithmetic, short formal logic
puzzles, or factual questions whose answer can be derived by inspection.

\#\# Examples\\
- "Fix the bug in CharField.\_\_init\_\_ that adds an invalid MaxLengthValidator":
 ["read", "edit", "exec"]\\
- "Write a bash script that monitors CPU usage and logs to /var/log/cpu.log":
  ["write", "exec"]\\
- "Who won the 2023 Ballon d'Or?":
  ["web\_search", "web\_fetch"]\\
- "What is the capital of France?":
  []\\
- "Parse /data/results.csv and plot a histogram":
  ["read", "exec"]\\
- "Install the missing dependency and re-run the test suite":
  ["exec"]\\
- "What is 17 * 43?":
  []\\

Output: a single JSON array of tool name strings, nothing else.\\

Task instruction: "task instruction (first 800 chars)"

\end{promptbox}
\caption{Schema routing prompt.}
\label{fig:routing_prompt}

\end{figure*}
\end{document}